\pdfoutput=1
\documentclass[10pt,twocolumn,letterpaper]{article}

\usepackage[pagenumbers]{cvpr} %

\usepackage{microtype}

\usepackage{multirow}
\usepackage{tabularx}
\usepackage{array}
\usepackage{fancyvrb}
\usepackage{colortbl}
\usepackage{placeins}
\definecolor{oursrow}{gray}{0.92}  %
\newcolumntype{L}{>{\raggedright\arraybackslash}X}

\newcommand{\ours}{GeoSGG\xspace}
\newcommand{\base}{NeuroSGG\xspace}

\newcommand{\RK}[1]{R@#1}
\newcommand{\mRK}[1]{mR@#1}
\newcommand{\nr}{--}                       %
\newcommand{\mk}[1]{\textsuperscript{#1}}  %
\newcommand{\best}[1]{\textbf{#1}}
\newcommand{\pred}[1]{\textit{#1}}         %
\DeclareMathOperator{\IoU}{IoU}
\DeclareMathOperator{\Cont}{Cont}

\renewcommand{\paragraph}[1]{\par\addvspace{0.5\baselineskip}\noindent\textbf{#1}}

\definecolor{cvprblue}{rgb}{0.21,0.49,0.74}
\usepackage[pagebackref,breaklinks,colorlinks,allcolors=cvprblue]{hyperref}

\title{Geometry-Guided Relational Reasoning for Open-Vocabulary Scene Graph Generation}

\author{Lukas Arzoumanidis \qquad Jannik Matijevic \qquad Youness Dehbi\\
HafenCity University Hamburg, Computational Methods Lab\\
{\tt\small \{lukas.arzoumanidis, jannik.matijevic, youness.dehbi\}@hcu-hamburg.de}
}

\begin{document}
\maketitle
\begin{abstract}
Scene graph generation (SGG), the task of representing an image as a graph of objects and their pairwise relationships, is dominated by models that are trained or fine-tuned on task-specific annotations. Such models generalize poorly beyond the vocabulary and the conventions of their training data, which limits their use in new domains.
We present an approach for open-vocabulary SGG that needs no task-specific training. It combines frozen foundation models with explicit geometry-guided relational reasoning and logical derivation.
A multimodal large language model (MLLM) first identifies visible thing and stuff categories, which a vision foundation model segments and deterministic rules canonicalize into disjoint scene nodes.
To guide single-pass relational inference, the approach pairs Set-of-Mark prompting with image-plane geometry, suggesting pairs from pixel-level contact and size-relative gaps.
Finally, deterministic graph assembly retains one predicate per ordered pair and applies answer set programming for symmetry closure.
We evaluate on the full PSG test split in both PredCls and SGDet using open-weight and commercial MLLMs, and on a VG150 subset in SGDet with open-weight MLLMs.
With GPT-6.1~Sol, we achieve 27.8 \RK{100} and 26.0 \mRK{100} in SGDet on PSG.
This exceeds the best previous training-free results by 12.1 and 8.6 points and establishes a new state of the art for approaches that require no task-specific training, while even outperforming two recent approaches that fine-tune MLLMs on scene graphs.
\end{abstract}

\section{Introduction}
\label{sec:intro}

\begin{figure}[t]
  \centering
  \includegraphics[width=\linewidth]{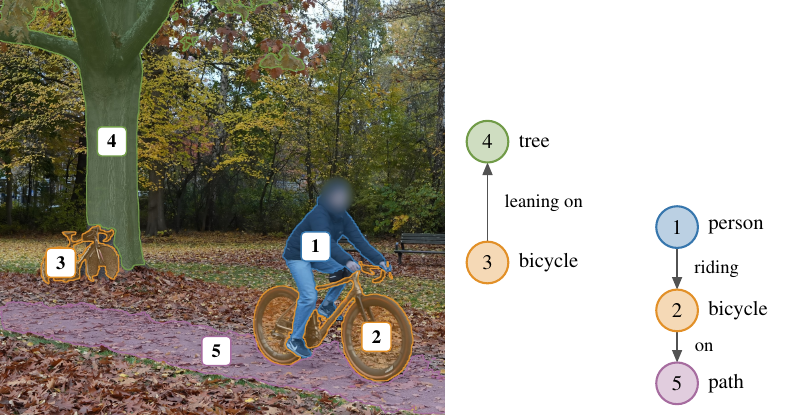}
  \caption{Example of a simplified grounded scene graph, with regions from our approach (see \cref{fig:supp-open} for the complete output). Numbers link each node to its region, and only the grounding shows which of the two bicycles the person rides.}
  \label{fig:teaser}
\end{figure}

A scene graph describes an image as a set of objects and their relations, such as \pred{person riding bicycle} (\cref{fig:teaser}). Each node is tied to the pixels that show the object, and each directed edge carries a predicate.
This structure supports visual question answering~\cite{hildebrandt2020scenegraphreasoningvisual}, image captioning~\cite{Yang_2019_CVPR} and embodied navigation~\cite{Singh_2023_ICCV}, because these tasks need to know who interacts with whom and in what way~\cite{krishna2017visual}.

Scene graph generation (SGG) has traditionally been dominated by closed-vocabulary approaches trained on fixed label sets. Classical models such as IMP~\cite{xu2017scene}, MOTIFS~\cite{zellers2018neural}, and VCTree~\cite{tang2019learning} classify objects and predicates over the predefined vocabularies of VG150~\cite{krishna2017visual,xu2017scene} or PSG~\cite{yang2022psg} by learning directly from their annotated graphs.
In contrast, while open-vocabulary SGG approaches relax these fixed label constraints, they still rely on supervised training over relation annotations~\cite{li2024pixels,kim2024llm4sgg,liu2025rahp,chen2025ovsgt,zhou2024openpsg} and thus remain tied to the domains and annotation conventions of their training data. Recent work has turned to multimodal large language models (MLLMs) that are adapted by supervised fine-tuning (SFT) or reinforcement learning (RL) on annotated scene graphs and generate the graph autoregressively as text~\cite{wang2024asmv2,xu2025spacesgg,chen2025r1sgg,feng2026sggr3}.

Yet, because both paradigms depend on curated scene graph annotations for training or fine-tuning, they remain costly to scale and have to be adapted again when the domain or its annotation conventions change. To bypass this annotation bottleneck, an emerging line of work builds on the rapid progress of frozen MLLMs and uses them in a strictly training-free manner, so that new images and vocabularies need no retraining~\cite{dutta2025owsgg,neurosgg2026}.

Thus far, however, approaches built on frozen MLLMs have struggled with spatial and relational grounding, leaving their accuracy far below that of the strongest fine-tuned MLLMs~\cite{chen2025r1sgg,feng2026sggr3}.
We argue that narrowing this gap does not require expensive fine-tuning on scene graph annotations, but rather a principled division of labor between neural perception and explicit geometry.
Specifically, while frozen MLLMs struggle with precise coordinate regression, they excel at open-ended visual recognition and at judging whether a relation holds once candidate regions are visually grounded and explicitly structured~\cite{yang2023som}.

We present \ours, a task-specific training-free geometry-guided relational reasoning approach for open-vocabulary SGG that combines frozen foundation models with explicit geometric operations and logical derivation.
An MLLM first identifies the visible thing and stuff categories, and a vision foundation model (VFM), SAM~3~\cite{carion2025sam3}, grounds them at the pixel level via text-prompted segmentation. Deterministic geometric rules canonicalize the resulting masks into scene nodes through score and area filtering, intra-class suppression, stuff union, and size-ordered disjoint region partitioning. A single MLLM pass then predicts pairwise relations across all objects simultaneously.
Rather than relying on visual marks alone, this relational inference is guided by pairing a full-resolution Set-of-Mark image~\cite{yang2023som} with explicit image-plane geometry in the prompt, supplying pairs suggested from pixel-level contact and size-relative gaps.
Finally, deterministic graph assembly keeps one predicate per ordered pair and applies answer set programming (ASP) for symmetry closure.

We evaluate \ours on the full PSG test split in both predicate classification (PredCls), where the annotated objects are given, and scene graph detection (SGDet), where they are predicted as well, using two open-weight MLLMs (Qwen~3.8 and Gemma~4) alongside the commercial GPT-6.1~Sol, and on a 3,000-image subset of the VG150 test split in SGDet with open-weight MLLMs. With GPT-6.1~Sol, \ours achieves 27.8 \RK{100} and 26.0 \mRK{100} in SGDet on PSG, establishing, to our knowledge, a new state of the art among approaches that require no task-specific training, while also leading this group with the open-weight Qwen~3.8 (27B). Notably, without updating any parameter weights, \ours surpasses two of the four recent MLLM approaches fine-tuned on scene graph annotations~\cite{wang2024asmv2,xu2025spacesgg} with every backbone, and with GPT-6.1~Sol by more than 12 points \RK{100}, though a performance gap naturally remains relative to the two approaches trained directly on the PSG training split~\cite{chen2025r1sgg,feng2026sggr3}.
Finally, compared to \base~\cite{neurosgg2026}, from which we adopt the alternating structure of frozen neural inference and deterministic processing, our geometry-guided approach gains, with the identical Gemma~4 backbone, +13.9 \RK{100} points in PredCls and +7.5 points in SGDet.

Our contributions are as follows:
\begin{itemize}
\item We introduce \ours, a training-free open-vocabulary SGG approach that canonicalizes text-prompted VFM masks into scene nodes via stuff union and size-ordered disjoint regions.

\item We propose geometry-guided relational prompting, pairing a full-resolution Set-of-Mark image~\cite{yang2023som} with pairs suggested from pixel-level contact and size-relative gaps.

\item We design a deterministic graph stage that keeps one predicate per ordered pair and enforces symmetry closure via answer set programming.

\end{itemize}

\section{Related Work}
\label{sec:related}

\paragraph{Supervised SGG.}
IMP~\cite{xu2017scene} introduced message passing over detected objects and the VG150 protocol. MOTIFS~\cite{zellers2018neural} showed that the most frequent predicate for a pair of object labels is a strong baseline, so such benchmarks reward dataset statistics. VCTree~\cite{tang2019learning}, GPS-Net~\cite{lin2020gpsnet} and RelTR~\cite{cong2023reltr} refined context modeling, while PSG~\cite{yang2022psg} replaced boxes with panoptic segments, with Pair-Net~\cite{wang2024pairnet}, HiLo~\cite{zhou2023hilo}, DSGG~\cite{dsgg_2024} and USG~\cite{wu2025usg} among its strongest models. Open-vocabulary approaches such as PGSG~\cite{li2024pixels}, LLM4SGG~\cite{kim2024llm4sgg}, RAHP~\cite{liu2025rahp}, OvSGTR~\cite{chen2025ovsgt} and OpenPSG~\cite{zhou2024openpsg} name novel classes but still train on relation annotations.

\paragraph{MLLM-based SGG.}
A recent family of approaches lets an MLLM write the graph as text. ASMv2~\cite{wang2024asmv2} and LLaVA-SpaceSGG~\cite{xu2025spacesgg} are instruction-tuned on large corpora of relation conversations and spatial scene graph descriptions. R1-SGG~\cite{chen2025r1sgg} fine-tunes an MLLM on annotated scene graphs and refines it with reinforcement learning whose rewards are computed against the annotated graph, and SGG-R\textsuperscript{3}~\cite{feng2026sggr3} likewise combines supervised fine-tuning, relation augmentation and reinforcement learning.
In contrast, OwSGG~\cite{dutta2025owsgg} uses an untuned MLLM to list the objects, detects them as boxes with Grounding DINO~\cite{liu2024groundingdino}, refines the candidate pairs and predicts their relations. \base~\cite{neurosgg2026} is training-free as well and grounds its nodes as masks with SAM~3. \ours belongs to this training-free group but, unlike OwSGG, works on pixel masks and panoptic regions and asks for all relations of an image in one prompt.

\paragraph{Visual prompting and spatial knowledge.}
SAM~3~\cite{carion2025sam3} extends promptable segmentation~\cite{kirillov2023sam,ren2024grounded} to short noun phrases and returns all matching instances. Set-of-Mark prompting~\cite{yang2023som} overlays numbered marks on an image so that an MLLM can refer to regions by number. \base and \ours both query SAM~3 with names chosen by the MLLM and both use numbered marks. \base further used a box abstraction inspired by the Region Connection Calculus~\cite{randell1992spatial} to reject predicates after prediction. \ours instead builds on the observation that what counts as near depends on the size of the objects~\cite{gapp1994basic,carlson2005far} and defines a size-relative gap between masks.

\section{Approach}
\label{sec:method}

\begin{figure}[t]
  \centering
  \includegraphics[width=\columnwidth]{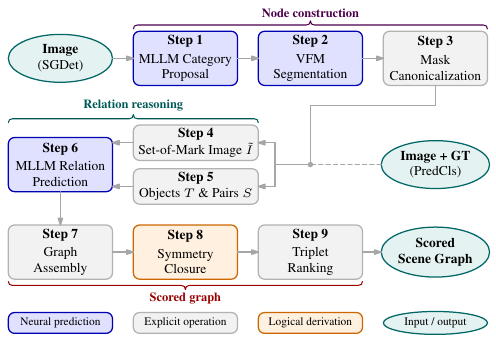}
\caption{The proposed approach. Blue marks neural predictions, grey explicit operations, orange logical derivation, and teal the inputs and the output. In the closed-vocabulary benchmark settings, and optionally in domain-specific usage, object labels enter at step~1 and predicates at step~6. Without them the MLLM names objects and relations freely in the open-vocabulary setting.}
  \label{fig:pipeline}
\end{figure}

\subsection{Overview}
\label{sec:overview}

Given an image $I$, scene graph generation returns a graph $G=(N,E)$ with nodes $N$ and directed edges $E$. Each node $n_i=(\ell_i,r_i,s_i)$ has a label $\ell_i$, a region $r_i$ given as a set of pixels, and a score $s_i\in[0,1]$. Each edge $(i,p,j,c)$ states a predicate $p$ from subject $i$ to object $j$ with a confidence $c\in[0,1]$. A benchmark fixes a set $\mathcal{C}$ of object labels and a set $\mathcal{P}$ of predicates, while in the open-vocabulary setting both are unrestricted. \ours builds $G$ in three stages and nine steps (\cref{fig:pipeline}). The node stage turns the image into the nodes $N$ with fixed regions, the relation stage asks an MLLM which relations hold between these nodes, and the graph stage checks its answer $A$, completes declared symmetries and ranks the relations, which yields ranked directed edges $E$.

While the components of our approach differ by design, they operate in a unified framework in which \emph{neural predictions} come from two frozen foundation models, with the MLLM proposing visible categories and predicting relations and the VFM, in this work SAM~3~\cite{carion2025sam3}, grounding those categories in the scene. \emph{Explicit operations} then use deterministic rules to construct the nodes, assemble the relation prompt, validate the output, and rank triplets, whereas \emph{logical derivation} occurs solely during symmetry closure. No model is trained and no parameter is fitted to scene graph annotations, as all prompts, thresholds, and rules remain fixed design choices shared across vocabularies. This division follows a single guiding principle whereby a step is delegated to a neural model only when it requires visual perception or semantics, while anything measurable on the pixel masks is computed deterministically. Consequently, image-plane geometry enters before the MLLM judges relations rather than as a filter afterwards, and because every node originates from a segmentation mask, the resulting graph cannot contain ungrounded objects.

\subsection{Node construction}
\label{sec:nodes}

\paragraph{Category proposal (step 1).}
The MLLM receives an image and proposes the categories that are visible, each once, as a list of \emph{things} and a list of \emph{stuff}. We write this first call as $\Phi(I,\mathcal{C})$, where $\Phi$ denotes the MLLM. Things are countable objects, such as persons or cars, and every instance becomes its own node. Stuff denotes surfaces and regions without a natural count, such as sky or road, and all regions of one stuff label become one node. In the open-vocabulary setting the MLLM chooses the categories freely, while in a closed-vocabulary benchmark setting it chooses them from the label lists, which it receives as text. Although a fixed label list would allow querying SAM~3 with every label directly, we keep the proposal step in the benchmark settings, so that they run the same steps as the open-vocabulary setting (\cref{sec:supp-dev}).

\paragraph{Segmentation (step 2).}
Each chosen label becomes one text query to SAM~3~\cite{carion2025sam3}, written as a short noun phrase (\cref{sec:supp-impl}). SAM~3 returns every matching region as a candidate $(m_k,s_k)$ with a binary mask $m_k$, which we obtain by thresholding the mask probability at 0.5, and a score $s_k\in[0,1]$. We keep the candidates with $s_k>0.5$, a score threshold that gave the highest node F1 among the thresholds evaluated on a development set (\cref{tab:supp-cutoff}), while the mask threshold is the SAM~3 default.

\paragraph{Canonicalization (step 3).}
One object can produce several overlapping masks, and one stuff category can come in fragments, so fixed rules with constant thresholds turn the candidates into nodes. Masks with fewer than 25 pixels are discarded, and within a thing label we visit the candidates by descending score and suppress a candidate $m_a$ if a kept candidate $m_b$ of the same label satisfies
\begin{equation}
  \IoU(m_a,m_b)\ge 0.55 \quad\text{or}\quad \Cont(m_a,m_b)\ge 0.85,
  \label{eq:suppress}
\end{equation}
where $\Cont(m_a,m_b)=|m_a\cap m_b|/\min(|m_a|,|m_b|)$ is the share of the smaller mask that lies inside the other. The containment test catches a fragment inside a larger mask of the same object, where the IoU stays small. This intra-class suppression never compares masks of different labels, since the mask of a person may rightly contain that of a handbag. The candidates $(m_k,s_k)$ of a stuff label are united into one node with the mask $m=\bigcup_k m_k$ and the highest score $s=\max_k s_k$. This \emph{stuff union} follows the panoptic convention~\cite{kirillov2019panoptic} of PSG, where a stuff class forms one region.

\begin{figure}[t]
  \centering
  \begin{subfigure}[t]{0.49\linewidth}
    \includegraphics[width=\linewidth]{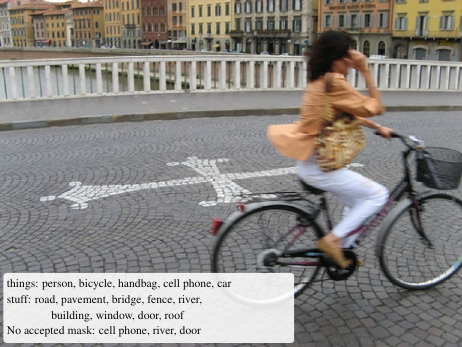}
    \caption{image and 14 proposed categories}
    \label{fig:nodes-a}
  \end{subfigure}\hfill
  \begin{subfigure}[t]{0.49\linewidth}
    \includegraphics[width=\linewidth]{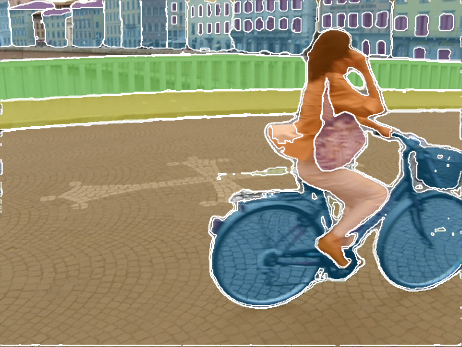}
    \caption{SAM~3 masks, each outlined (66)}
    \label{fig:nodes-b}
  \end{subfigure}

  \medskip
  \begin{subfigure}[t]{0.49\linewidth}
    \includegraphics[width=\linewidth]{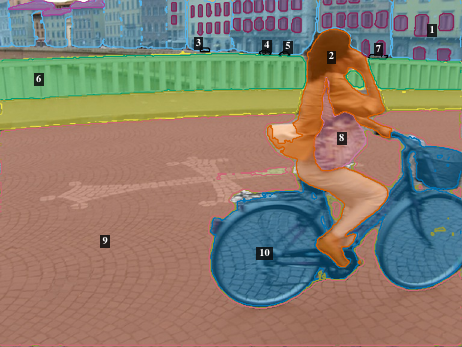}
    \caption{nodes within each label (14)}
    \label{fig:nodes-c}
  \end{subfigure}\hfill
  \begin{subfigure}[t]{0.49\linewidth}
    \includegraphics[width=\linewidth]{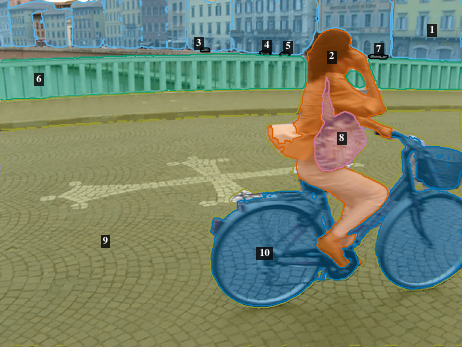}
    \caption{canonical regions, numbered (10)}
    \label{fig:nodes-d}
  \end{subfigure}

  \medskip
  \includegraphics[width=\linewidth]{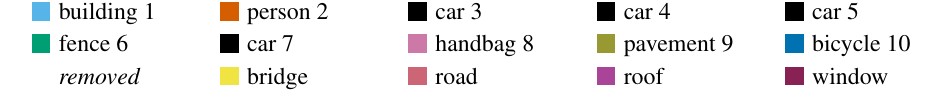}
\caption{Node construction: (a) the MLLM proposes 14 categories, (b) SAM~3 returns 66 masks for 11 of them, (c) filtering, duplicate suppression and the stuff union leave 14 nodes, (d) region preparation yields 10 nodes with disjoint regions, numbered in reading order. (COCO image 450940, CC BY-NC-SA 2.0)}
  \label{fig:nodes}
\end{figure}

\paragraph{Region preparation (step 3).}
The kept masks can still overlap, because SAM~3 answers each query on its own, so region preparation assigns each pixel to at most one node. The nodes are visited in a fixed order $\prec$, in which things come before stuff, as in Panoptic FPN~\cite{kirillov2019panopticfpn}. Among things, smaller masks come first and a higher score breaks ties, while stuff follows by descending score. Node $i$ receives the pixels of its mask that no earlier kept node has claimed,
\begin{equation}
  r_i \;=\; m_i \setminus \bigcup_{j\prec i} r_j ,
  \label{eq:regions}
\end{equation}
and it is removed before it claims any pixel if $|r_i|<\tfrac12|m_i|$. Visiting smaller things first protects nested objects, such as a tie on a person, whose pixels the larger mask would otherwise take. The half rule follows the fusion rule of Panoptic FPN~\cite{kirillov2019panopticfpn} and keeps heavily clipped nodes out of the prompt. Otherwise a bridge that is already covered by a fence and the pavement would remain as scattered edge pixels (\cref{fig:nodes}). The node stage thus ends with $n$ nodes whose regions are pairwise disjoint, $r_i\cap r_j=\emptyset$ for $i\neq j$. Area and box of every node are then computed again from $r_i$, and all later steps and the evaluation use these regions.

\subsection{Geometry-guided relation reasoning}
\label{sec:request}

The MLLM receives one relation prompt per image, so it sees every object when it answers. The prompt carries three kinds of evidence, the marked image $\tilde I$, the object list $T$ and the suggested pairs $S$.

\paragraph{Marked image (step 4).}
We index the $n$ nodes from $1$ to $n$ in reading order of their upper-left bounding-box coordinates and render a full-resolution Set-of-Mark~\cite{yang2023som} overlay $\tilde{I}$ directly in place of the raw image. Specifically, each region $r_i$ is blended with a palette color $\kappa_i$ at $\alpha=0.2$, yielding $\tilde{I}(u)=(1-\alpha)\,I(u)+\alpha\,\kappa_i$ for all $u\in r_i$, so that the object stays visible under its mark, and a compact, high-contrast tag shows the number $i$. Because colors serve purely for visual separation and labels are omitted from the overlay, the MLLM references regions strictly by their numeric indices $i$, which tells apart instances of the same category.

\begin{figure}[t]
  \centering
  \begin{subfigure}[t]{0.2152\linewidth}
    \includegraphics[width=\linewidth]{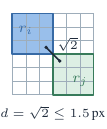}
    \caption{contact}
    \label{fig:pairs-a}
  \end{subfigure}\hfill
  \begin{subfigure}[t]{0.3633\linewidth}
    \includegraphics[width=\linewidth]{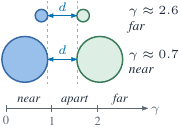}
    \caption{size-relative gap}
    \label{fig:pairs-b}
  \end{subfigure}\hfill
  \begin{subfigure}[t]{0.3785\linewidth}
    \includegraphics[width=\linewidth]{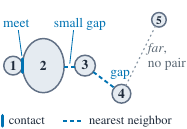}
    \caption{suggested pairs}
    \label{fig:pairs-c}
  \end{subfigure}

  \medskip
  \begin{subfigure}{\linewidth}
\begin{Verbatim}[fontsize=\scriptsize,frame=single,framesep=3pt,commandchars=\\\{\}]
Pairs whose regions meet:
\textrm{[\ldots]}
- 2 (person) and 4 (handbag)
\textrm{[\ldots]}
Each object's nearest neighbour among the objects
its region does not meet, closest first:
\textrm{[\ldots]}
- 4 (handbag) and 6 (bicycle): small gap
\textrm{[\ldots]}
\end{Verbatim}
    \vspace{-6pt}
    \caption{text in the prompt}
    \label{fig:pairs-d}
  \end{subfigure}
\caption{Geometry guidance: (a) two regions are in contact if their closest pixels are adjacent, including diagonally, (b) non-touching pairs are evaluated by their gap $d$ relative to the region sizes, meaning that the same pixel gap can be far for small regions but near for large ones, (c) the list of suggested pairs retains every pair in contact along with the closest non-touching neighbor of each node, unless that neighbor is classified as far, (d) the resulting pair list passed to the MLLM for the scene in \cref{fig:nodes}, shortened.}
  \label{fig:pairs}
\end{figure}

\paragraph{Object list and suggested pairs (step 5).}
One row per node gives its number, label and type (thing or stuff), so that the answer can name every object by the number on its tag.
For $n$ nodes there are $n(n-1)$ ordered pairs, and most of them carry no annotated relation. A list of pairs worth checking, derived from two measurements in the image plane, therefore guides the MLLM. Let
\begin{equation}
  d(i,j) \;=\; \min_{u\in r_i,\; v\in r_j} \lVert u-v\rVert_2
  \label{eq:dist}
\end{equation}
be the smallest distance between the pixels of two regions. Two regions are in \emph{contact} if $d(i,j)\le 1.5$ pixels, which admits exactly the eight neighbors of a pixel (\cref{fig:pairs}a). For all other pairs, a distance in pixels says little on its own. A gap of fifty pixels separates two cups clearly, while two buildings with this gap stand side by side (\cref{fig:pairs}b). We therefore measure the gap relative to the size of the regions,
\begin{equation}
  \gamma(i,j) \;=\; \frac{d(i,j)}{\tfrac12\bigl(\sqrt{|r_i|}+\sqrt{|r_j|}\bigr)} ,
  \label{eq:gap}
\end{equation}
where the square root of the area serves as the size of a region, so $\gamma=1$ means a gap as wide as the mean size of the two regions. A pair is \emph{near} if $\gamma<1$, \emph{apart} if $1\le\gamma\le 2$, and \emph{far} otherwise, where we fixed the bounds in advance without tuning them. The normalization follows the finding that what counts as near depends on the size of the objects~\cite{gapp1994basic,carlson2005far}.

The list of suggested pairs combines all unordered pairs of touching nodes with an additional pair connecting each node $i$ to its nearest non-touching neighbor $\nu(i)$, which minimizes $d(i,j)$ among all separated nodes, unless their gap is far,
\begin{align}
  S_{\mathrm{c}} &= \bigl\{\{i,j\} \mid i\neq j,\; d(i,j)\le 1.5\bigr\}, \label{eq:contact}\\
  S_{\mathrm{nn}} &= \bigl\{\{i,\nu(i)\} \mid \gamma(i,\nu(i))\le 2\bigr\}. \label{eq:nnset}
\end{align}
A pair of $S_{\mathrm{nn}}$ carries the words \emph{small gap} if it is near and \emph{gap} if it is apart (\cref{fig:pairs}c,d). The list $S=S_{\mathrm{c}}\cup S_{\mathrm{nn}}$ thus contains all contact pairs and at most $n$ further pairs.

This list acts as an open suggestion rather than a hard filter, leaving every ordered pair available so the model can still predict relations outside the list. Moreover, these geometric cues do not prescribe specific predicates, because boundary contact only means that two regions meet in the 2D image rather than physically touching in the 3D scene, and the MLLM decides which relation the image actually shows. Image-plane geometry thus guides the MLLM's attention during reasoning, whereas filtering relations after generation can only remove predictions and never add a missed one.

\paragraph{Relation prediction (step 6).}
A system prompt, identical for all images of a vocabulary, states the task, explains the marks, lists the allowed predicates if there are any, and gives the rules and the answer format (\cref{sec:supp-impl}). The rules ask the model to consider every pair, to give at most one relation per ordered pair with the most specific predicate that the image shows, and to leave out pairs whose relation the image does not show. The answer of this second call, $A=\Phi(\tilde I,T,S,\mathcal{P})$, is a set of stated relations $(i,p,j,c)$, each with a few words of evidence and a confidence $c\in[0,1]$, which later ranks the relations. In the benchmark settings the prompt deliberately names no kind of relation to look for, since naming the relations that a benchmark annotates would bias the answers towards what it rewards (\cref{sec:analysis}), whereas a domain-specific system prompt is meant to guide the graph (\cref{sec:modes}).

\subsection{Scored graph}
\label{sec:graph}

\paragraph{Answer check (step 7).}
An answer is valid if every stated relation $(i,p,j,c)\in A$ names two listed nodes, $i,j\in\{1,\dots,n\}$, an allowed predicate, $p\in\mathcal{P}$, and a confidence $c\in[0,1]$. An invalid answer triggers one repair request that contains the error, and if the repair fails as well, the image gets no graph and counts as zero in the evaluation.

\paragraph{Predicate selection (step 7).}
Let $A_{ij}\subseteq A$ be the relations that the model states from $i$ to $j$. If $A_{ij}$ holds several predicates, the graph keeps the most confident one. A tie goes to a specific predicate over a generic spatial one, because the prompt asks for the most specific predicate, and a remaining tie goes to the relation stated first. Each benchmark vocabulary declares its generic spatial predicates, which are \pred{over}, \pred{in front of}, \pred{beside}, \pred{on} and \pred{in} for PSG. We write $E_0$ for the remaining relations, at most one per ordered pair.

\paragraph{Symmetry closure (step 8).}
For each vocabulary, we manually specify the symmetric predicates $\mathcal{P}_{\mathrm{sym}}\subseteq\mathcal{P}$ that hold in both directions, namely \pred{beside} for PSG, \pred{near} for VG150, and none in the open-vocabulary setting. When the model states a symmetric relation from $i$ to $j$ and nothing from $j$ to $i$, the closure adds the converse with the same confidence,
\begin{equation}
\begin{split}
  E \;=\; E_0 \,\cup\, \bigl\{(j,p,i,c) \;\bigm|\;& (i,p,j,c)\in E_0,\\[-1pt]
  & p\in\mathcal{P}_{\mathrm{sym}},\; A_{ji}=\emptyset \bigr\} .
\end{split}
  \label{eq:closure}
\end{equation}
As the only step that derives a relation by a rule, the closure uses a two-rule answer set program in clingo~\cite{gebser2019clingo} (\cref{sec:supp-impl}).

\paragraph{Relation ranking (step 9).}
Each relation receives the score
\begin{equation}
  \sigma(i,p,j) \;=\; s_i \cdot c \cdot s_j .
  \label{eq:score}
\end{equation}
The relations of an image are ordered by descending $\sigma$, and the evaluation reads the first $K$ of them. In SGDet the segmentation scores separate relations with equal confidences, whereas in PredCls every node has score 1. Relations added by the symmetry closure follow all stated relations of the image, so a derived relation never displaces a stated one from the top-$K$ predictions. The score only orders relations, since the confidence assigned by the MLLM is not probabilistic.

\subsection{Vocabularies and settings}
\label{sec:modes}

Our approach supports the \emph{open-vocabulary setting}, in which the MLLM names objects and relations freely, and the benchmark settings \emph{PSG} and \emph{VG150}, in which the label lists enter the two prompts as text and the answers are restricted to them so that they can be scored.
A \emph{domain-specific} setting accepts a user-defined system prompt along with an optional label list or additional context. This prompt can define the predicates of a domain and state what the graph should report, so the focus of the MLLM is guided by text alone and without training. VG150 annotates boxes and object parts, so it keeps overlapping masks and splits the contact pairs into nested, partly overlapping and edge-touching pairs. SGDet runs all nine steps, while PredCls replaces steps~1--3 with segments and labels, entering step~4 with score 1 (\cref{fig:pipeline}).

\section{Experiments}
\label{sec:experiments}

\subsection{Setup}
\label{sec:setup}

\paragraph{Benchmarks and metrics.}
PSG~\cite{yang2022psg} annotates 80 thing classes, 53 stuff classes and 56 predicates on COCO images~\cite{lin2014coco}. We evaluate on its full test split of 2,186 entries, of which the 2,177 with annotated relations are scored. We report recall (\RK{$K$}), the share of annotated relations found among the $K$ highest-ranked relations of an image, and mean recall (\mRK{$K$}), which averages the recall over the predicates so that rare predicates count as much as frequent ones, for $K\in\{20,50,100\}$. A predicted relation matches when its three labels agree with an annotated relation and both masks reach an IoU of at least 0.5 with the annotated segments. We use the official PSG evaluator~\cite{yang2022psg} and give the scores of a second evaluator~\cite{lorenz2024fair} in \cref{sec:supp-eval}. An image without a graph counts as zero, which occurred only with Gemma~4. VG150~\cite{krishna2017visual,xu2017scene} serves as a transfer test to a second vocabulary and to matching on boxes, for which we run SGDet on the 3,000 test images that \base used~\cite{neurosgg2026}.

\paragraph{Backbones and development.}
We use three MLLMs, the open-weight Gemma~4 (31B)~\cite{gemma4} and Qwen~3.8 (27B)~\cite{qwen38}, which we host locally, and the commercial GPT-6.1~Sol~\cite{gpt61sol}. On VG150 we also run Qwen~3.6 (35B)~\cite{qwen36}, a backbone that \base also used, for a direct comparison in \cref{tab:lineage}. In SGDet, SAM~3 segments the proposed categories for every backbone, while PredCls uses the annotated segments. The decoding settings of the MLLMs, such as the temperature, are given in \cref{sec:supp-eval}.
We settled all design choices on 400 randomly selected PSG training images, which we call the development set, and changed one component at a time. The only exception is the rule that ranks derived relations last, which we added after the first test run (\cref{sec:supp-eval}).

\subsection{Comparison groups}
\label{sec:fair}

Published PSG numbers come from approaches that use scene graph annotations in very different ways, so we distinguish three groups. \emph{Task-specific training-free} approaches fit no parameter to scene graph annotations. A benchmark vocabulary reaches their frozen models only as a list of words. This group contains \ours, \base~\cite{neurosgg2026}, OwSGG~\cite{dutta2025owsgg} and untuned MLLMs that are prompted for a graph directly.

\emph{MLLMs fine-tuned on scene graphs} start from the same kind of general-purpose model but update its weights with scene graph annotations. R1-SGG~\cite{chen2025r1sgg} first trains the MLLM with supervised fine-tuning on annotated scene graphs and then continues with reinforcement learning, where the reward is computed by matching the generated graph against the annotated one. SGG-R\textsuperscript{3}~\cite{feng2026sggr3} likewise combines supervised fine-tuning on annotated graphs with reinforcement learning. ASMv2~\cite{wang2024asmv2} and LLaVA-SpaceSGG~\cite{xu2025spacesgg} are instruction-tuned on relation corpora that are built from existing relation annotations. In all four cases, gradient updates teach the model which objects and predicates annotators mark and how densely they mark them, so fine-tuning is a supervised training on this task.

\emph{Supervised specialist models}, with a closed or an open vocabulary, are trained on the PSG training annotations with an architecture built for the task~\cite{yang2022psg,wang2024pairnet,zhou2023hilo,dsgg_2024,wu2025usg,zhou2024openpsg}.

A like-for-like comparison exists only within the first group, and it is our primary comparison. Beyond it, the fine-tuned MLLMs are the most informative reference, because they differ from the training-free group in one main factor, the use of scene graph annotations. The margin to these baselines therefore reflects the benefit of explicit supervision. Supervised specialist models, in contrast, show how well a model can fit the annotation conventions of a benchmark once it has seen the training split, and we list them in \cref{tab:supp-full} only for orientation.

The protocols differ as well, because all MLLM baselines are matched on bounding boxes, while \ours is matched on masks, generally the stricter criterion~\cite{kirillov2019panoptic,yang2022psg}, and some baselines use another split or state only one $K$. Trained models may rank several predicates for one object pair~\cite{lorenz2024fair} and fill all $K$ places, while \ours keeps one predicate and states only the relations it considers shown, on average 14 to 31 per image (\cref{sec:supp-more}). Whenever these protocol differences introduce a bias, they disadvantage \ours, and \cref{tab:main} explicitly marks each case.

\begin{table*}[t]
  \centering
  \caption{Results on the PSG test split in percent. Approaches are grouped by their use of scene graph annotations, and the best training-free result per column is bold. A dash means not reported, and a paper that gives a single $K$ appears under $K=100$. \ours and \base are matched on masks with the official PSG evaluator. Marks denote deviations from this protocol. \mk{b}~Matched on boxes. \mk{v}~Validation split. \mk{k}~$K$ not stated. \mk{r}~As reported by Feng \etal~\cite{feng2026sggr3}.}
  \label{tab:main}
  \small
  \setlength{\tabcolsep}{3.4pt}
  \resizebox{\textwidth}{!}{%
  \begin{tabular}{@{}l ccc ccc c ccc ccc@{}}
    \toprule
     & \multicolumn{6}{c}{Predicate Classification (PredCls)} & & \multicolumn{6}{c}{Scene Graph Detection (SGDet)} \\
    \cmidrule(lr){2-7}\cmidrule(l){9-14}
    Approach & \RK{20} & \RK{50} & \RK{100} & \mRK{20} & \mRK{50} & \mRK{100} & & \RK{20} & \RK{50} & \RK{100} & \mRK{20} & \mRK{50} & \mRK{100} \\
    \midrule
    \multicolumn{14}{@{}l}{\textit{Multimodal LLMs, \textbf{no} supervised fine-tuning on scene graph annotations}} \\
    Qwen2-VL 7B, untuned~\cite{chen2025r1sgg}\mk{b,k} & \nr & \nr & \nr & \nr & \nr & \nr & & \nr & \nr & 3.18 & \nr & \nr & 4.33 \\
    OwSGG, Qwen2-VL 72B~\cite{dutta2025owsgg}\mk{b,v} & \nr & \nr & \nr & \nr & \nr & \nr & & 7.36 & 10.68 & 13.98 & 7.22 & 10.49 & 13.67 \\
    Qwen2.5-VL 32B, untuned~\cite{feng2026sggr3}\mk{b} & \nr & \nr & \nr & \nr & \nr & \nr & & \nr & \nr & 15.69 & \nr & \nr & 17.38 \\
    \base, Gemma~4 31B~\cite{neurosgg2026} & 24.3 & 24.5 & 24.5 & 14.2 & 14.3 & 14.3 & & 12.7 & 12.7 & 12.7 & 9.0 & 9.0 & 9.0 \\
    \base, Qwen~3.6 35B~\cite{neurosgg2026} & 30.3 & 30.5 & 30.5 & 20.5 & 20.6 & 20.6 & & 15.7 & 15.7 & 15.7 & 12.3 & 12.3 & 12.3 \\
    \rowcolor{oursrow} \ours, Gemma~4 31B (ours) & 35.47 & 38.31 & 38.38 & 16.16 & 17.20 & 17.22 & & 19.60 & 20.13 & 20.16 & 9.99 & 10.17 & 10.17 \\
    \rowcolor{oursrow} \ours, Qwen~3.8 27B (ours) & 39.43 & 40.30 & 40.31 & 27.68 & 28.03 & 28.03 & & 21.82 & 22.02 & 22.03 & 19.25 & 19.35 & 19.35 \\
    \rowcolor{oursrow} \ours, GPT-6.1~Sol (ours) & \best{40.90} & \best{46.99} & \best{48.25} & \best{28.74} & \best{35.53} & \best{37.62} & & \best{25.15} & \best{27.51} & \best{27.78} & \best{23.77} & \best{25.89} & \best{26.02} \\
    \midrule
    \multicolumn{14}{@{}l}{\textit{Multimodal LLMs, supervised fine-tuning on scene graph annotations}} \\
    ASMv2 13B~\cite{wang2024asmv2}\mk{b,r} & \nr & \nr & \nr & \nr & \nr & \nr & & \nr & \nr & 14.80 & \nr & \nr & 11.80 \\
    LLaVA-SpaceSGG 13B~\cite{xu2025spacesgg}\mk{b,r} & \nr & \nr & \nr & \nr & \nr & \nr & & \nr & \nr & 15.40 & \nr & \nr & 13.20 \\
    R1-SGG 7B~\cite{chen2025r1sgg}\mk{b,k} & \nr & \nr & \nr & \nr & \nr & \nr & & \nr & \nr & 43.48 & \nr & \nr & 33.71 \\
    SGG-R\textsuperscript{3} 3B~\cite{feng2026sggr3}\mk{b} & \nr & \nr & \nr & \nr & \nr & \nr & & \nr & \nr & 52.49 & \nr & \nr & 44.30 \\
    \bottomrule
  \end{tabular}}
\end{table*}

\subsection{Results on PSG}
\label{sec:results}

\paragraph{Training-free approaches.}
\Cref{tab:main} shows that \ours sets a new state of the art in the training-free group. In SGDet, the best previous training-free results are 15.7 \RK{100}, reached by \base and by an untuned Qwen2.5-VL (32B), and 17.4 \mRK{100}, reached by the latter. \ours with GPT-6.1~Sol obtains 27.8 and 26.0, which is 12.1 and 8.6 points higher. This lead does not depend on the commercial model, since with the open-weight Qwen~3.8 (27B) \ours still obtains 22.0 and 19.4 and stays ahead of the untuned 32B model and of OwSGG with its 72B model. With Gemma~4, \ours leads the earlier approaches in recall (20.2) but not in mean recall (10.2), because its matches come mostly from frequent predicates. In PredCls, where only \base reports numbers in this group, \ours raises \RK{100} from 30.5 to 48.3 and \mRK{100} from 20.6 to 37.6.

\paragraph{Fine-tuned MLLMs.}
Without any fine-tuning, \ours surpasses ASMv2 and LLaVA-SpaceSGG with all three backbones in \RK{100}, and with Qwen~3.8 and GPT-6.1~Sol also in \mRK{100}. R1-SGG and SGG-R\textsuperscript{3}, which are fine-tuned on PSG training graphs, remain clearly ahead. The distance from \ours to R1-SGG is 15.7 points \RK{100} and 7.7 points \mRK{100}, reflecting the missing scene graph supervision. It is about half as large in mean recall as in recall, which suggests that supervision helps most with the frequent predicates. However, this advantage depends on training on the same benchmark, as R1-SGG fine-tuned on VG150 instead of PSG reaches only 9.1 recall and 5.1 mean recall on PSG, against 43.5 and 33.7~\cite{chen2025r1sgg}.

\subsection{Comparison with identical backbones}
\label{sec:lineage}

\begin{table}[t]
  \centering
  \caption{\base and \ours with identical backbones, as \RK{100} and \mRK{100} in percent with the gain in parentheses. The VG150 rows use the same 3,000 test images. There, \base decoded at temperature 0 and \ours at temperature 1.}
  \label{tab:lineage}
  \small
  \setlength{\tabcolsep}{3.2pt}
  \resizebox{\linewidth}{!}{%
  \begin{tabular}{@{}llcccc@{}}
    \toprule
     & & \multicolumn{2}{c}{\base~\cite{neurosgg2026}} & \multicolumn{2}{c}{\ours} \\
    \cmidrule(lr){3-4}\cmidrule(l){5-6}
    Benchmark & Backbone & R & mR & R & mR \\
    \midrule
    PSG, PredCls & Gemma~4 & 24.5 & 14.3 & 38.4 {\scriptsize(+13.9)} & 17.2 {\scriptsize(+2.9)} \\
    PSG, SGDet & Gemma~4 & 12.7 & 9.0 & 20.2 {\scriptsize(+7.5)} & 10.2 {\scriptsize(+1.2)} \\
    VG150, SGDet & Gemma~4 & 3.9 & 2.7 & 7.5 {\scriptsize(+3.5)} & 5.4 {\scriptsize(+2.7)} \\
    VG150, SGDet & Qwen~3.6 & 4.1 & 2.7 & 5.9 {\scriptsize(+1.8)} & 5.6 {\scriptsize(+2.9)} \\
    \bottomrule
  \end{tabular}}
\end{table}

With the identical Gemma~4 backbone, \ours improves \RK{100} on PSG over \base by 13.9 points in PredCls and by 7.5 points in SGDet, so the gain comes from the approach and not from the backbone (\cref{tab:lineage}). In PredCls, where the nodes are given, this improvement stems from the relation prompt and the graph stage alone (\cref{tab:supp-diff}). Mean recall rises less with this backbone, by 2.9 and 1.2 points, so Gemma~4 gains mostly on frequent predicates, whereas the stronger backbones show a much smaller gap between recall and mean recall (\cref{tab:main}).
On VG150, whose scores influenced no design choice, \ours roughly doubles the mean recall of \base with both shared backbones and reaches 8.7 \RK{100} and 6.3 \mRK{100} with Qwen~3.8. The absolute VG150 values stay low, which \base attributed to sparse output and to annotation conventions that favor a few frequent predicates~\cite{neurosgg2026}.

\subsection{Analysis}
\label{sec:analysis}

\paragraph{Recall per predicate.}
Predicates that describe a visible interaction are found reliably (\cref{fig:predicates}), and in PredCls \pred{riding}, \pred{holding} and \pred{standing on} are matched in about 70 to 85\,\% of the cases with every backbone. Four predicates, \pred{attached to}, \pred{enclosing}, \pred{playing} and \pred{talking to}, are almost never matched even with annotated nodes, probably because their use in PSG follows conventions that the neutral prompt does not convey. PSG annotates, for instance, \pred{person playing skateboard}, where the MLLMs state \pred{riding} or \pred{standing on} (\cref{sec:supp-more}). A model trained on the PSG training split learns such conventions, even where another predicate describes the image equally well or better. The backbones differ most on predicates that need a fine judgement of activity or depth, such as \pred{walking on}, \pred{eating} and \pred{in front of}.

\paragraph{Node recall per class.}
The step from PredCls to SGDet costs 18 to 21 points \RK{100} with every backbone, so predicting the nodes instead of receiving them loses more than 40\,\% of the recall.
The losses concentrate on classes with an ambiguous label or extent, such as \pred{table} against \pred{dining table}, \pred{tree}, \pred{building} and \pred{paper} (\cref{fig:supp-nodes}).

\begin{table}[t]
  \centering
\caption{Change of \RK{100} and \mRK{100} in points relative to \cref{tab:main}, on the PSG test split. \emph{No suggested pairs} removes the suggested pairs from the relation prompt. The \emph{PSG-informed prompt} adds statistics of the PSG training annotations and illustrates how much a prompt tailored to the benchmark can guide the MLLM.}
  \label{tab:ablation}
  \small
  \setlength{\tabcolsep}{3.6pt}
  \begin{tabular}{@{}llcccc@{}}
    \toprule
     & & \multicolumn{2}{c}{PredCls} & \multicolumn{2}{c}{SGDet} \\
    \cmidrule(lr){3-4}\cmidrule(l){5-6}
    Variant & Backbone & R & mR & R & mR \\
    \midrule
    No suggested pairs & Qwen~3.8 & $-2.9$ & $-1.3$ & \nr & \nr \\
    \midrule
    PSG-informed & Qwen~3.8 & $+3.6$ & $+0.8$ & $+2.3$ & $+0.4$ \\
    prompt & GPT-6.1~Sol & $+5.9$ & $+4.1$ & $+4.5$ & $+3.6$ \\
    \bottomrule
  \end{tabular}
\end{table}

\paragraph{Ablations and runtime.}
On the test split, removing the suggested pairs from the relation prompt lowers \RK{100} by 2.9 points with Qwen~3.8 in PredCls (95\,\% interval 2.3 to 3.6, \cref{tab:ablation}), while the loss of 1.3 points in \mRK{100} is not statistically significant. The suggested pairs cover 89.9\,\% of the annotated triplets, and showing them adds 416 matched triplets on these pairs, against 5 lost on all others. The symmetry closure adds 0.4 to 2.0 points \RK{100} across backbones and tasks and never lowers the recall of an image (\cref{tab:supp-closure}). On the development set, merging all masks of a stuff label into one node, instead of suppressing the overlapping ones, raised node precision by 16.9 points, and a color fill without outline gave the highest recall among five marking styles (\cref{sec:supp-dev}). Two additions to each suggested pair, a note on direction and depth~\cite{lin2025da3} and a hint on possible predicates, did not raise recall and were dropped (\cref{sec:supp-ext}). One image takes on average 19 seconds with Qwen~3.8 and 146 seconds with GPT-6.1~Sol in SGDet (\cref{fig:supp-time}).

\paragraph{PSG-informed prompt.}
A PSG-informed system prompt adds per-predicate statistics of the PSG training annotations to the final prompt as context (\cref{sec:supp-dev}) and shows how far text alone guides the MLLM. It raises \RK{100} by 2.3 to 5.9 points and \mRK{100} by 0.4 to 4.1 points (\cref{tab:ablation}), up to 32.3 and 29.6 in SGDet with GPT-6.1~Sol. The gains come from annotation conventions, since the recall of \pred{over}, whose most frequent PSG pairs have the sky as subject, rises by 15 to 37 points and \pred{playing} reaches about 30\,\%, while \pred{riding} falls by 9 to 14 points. No weight is updated, but the prompt uses PSG training annotations, so we report these runs separately from \ours (\cref{sec:fair}). Repeated runs of Qwen~3.8 gave identical scores (\cref{sec:supp-eval}), so its gains are not run-to-run noise.

\subsection{Open-vocabulary and domain-specific usage}
\label{sec:open}

\begin{figure}[t]
  \centering
  \begin{subfigure}[t]{0.47\linewidth}
    \includegraphics[width=\linewidth]{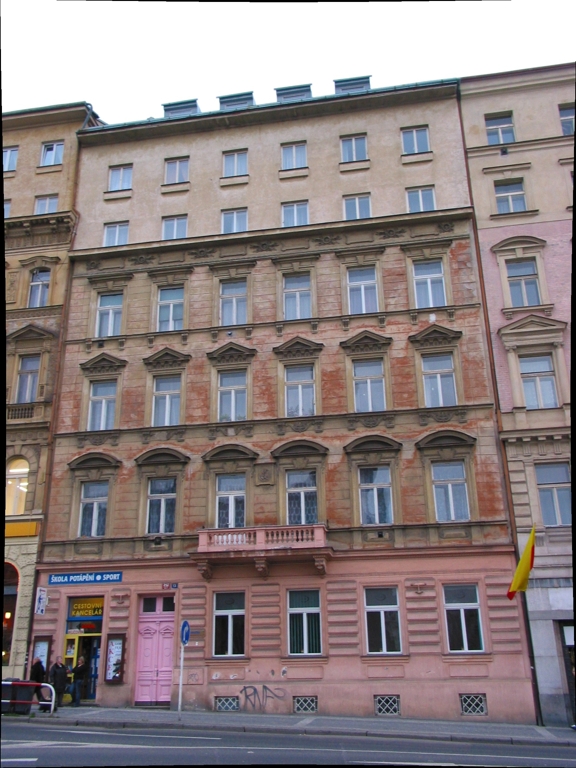}
    \caption{facade image}
    \label{fig:domain-a}
  \end{subfigure}\hfill
  \begin{subfigure}[t]{0.47\linewidth}
    \includegraphics[width=\linewidth]{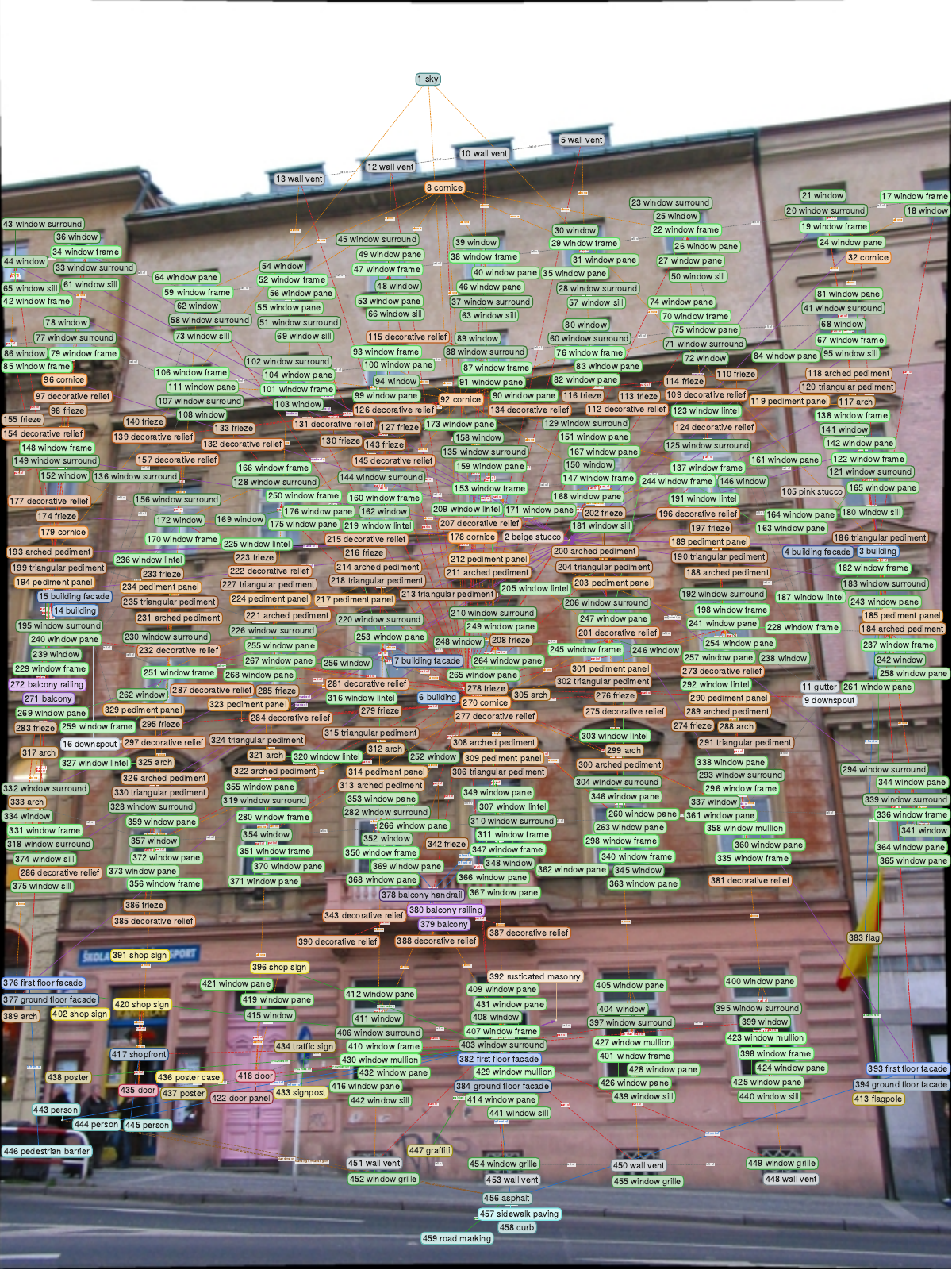}
    \caption{facade scene graph}
    \label{fig:domain-b}
  \end{subfigure}

  \vspace{2pt}
  \begin{subfigure}[t]{0.47\linewidth}
    \includegraphics[width=\linewidth]{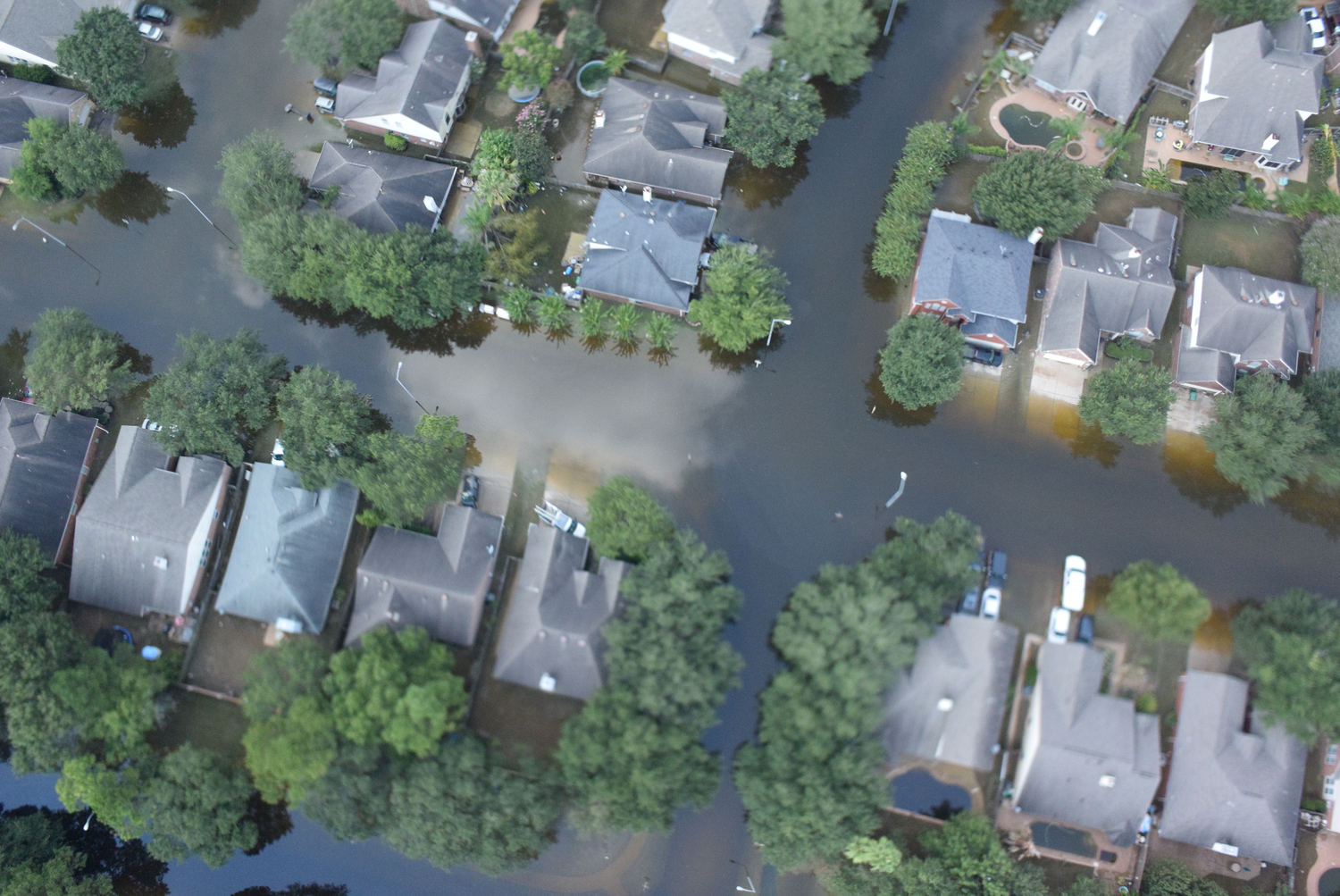}
    \caption{flood image}
    \label{fig:domain-c}
  \end{subfigure}\hfill
  \begin{subfigure}[t]{0.47\linewidth}
    \includegraphics[width=\linewidth]{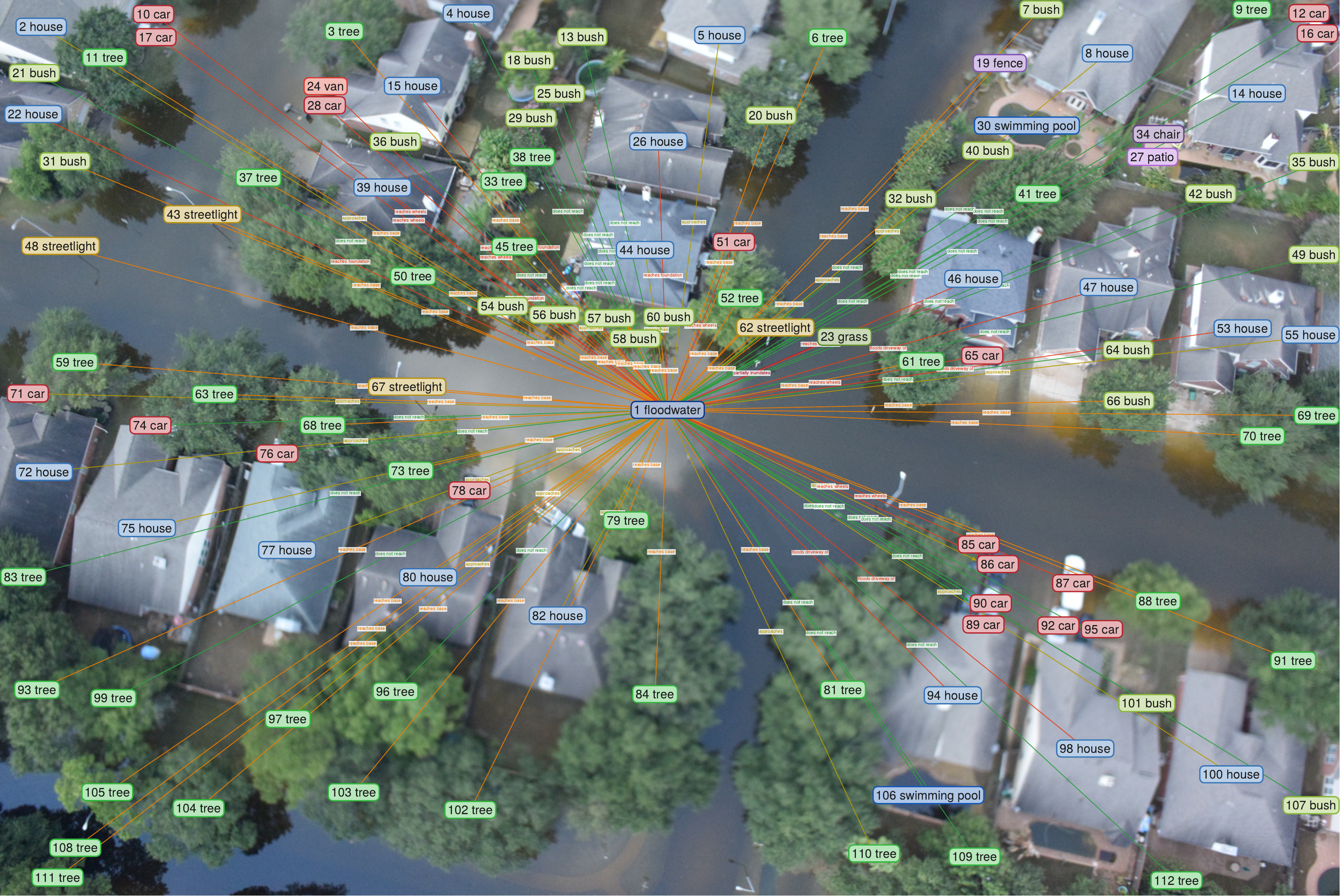}
    \caption{flood scene graph}
    \label{fig:domain-d}
  \end{subfigure}
  \caption{Domain-specific usage with GPT-6.1~Sol and an open vocabulary on images from outside the benchmarks, with each scene graph drawn in the image plane. (a, b) A facade from eTRIMS~\cite{korc-forstner-tr09-etrims} under a prompt focused on the facade composition, with 459 nodes and 794 relations. (c, d) An aerial image from FloodNet~\cite{9460988} under a prompt focused on the flooding, with 112 nodes and 111 relations.}
  \label{fig:domain}
\end{figure}

Without a label list, our approach names objects and relations freely, and a focus paragraph in its two system prompts directs it to a domain without any training. \Cref{fig:domain} shows two such graphs for images from outside the benchmarks. For the facade, which is described with overlapping regions as in the VG150 setting, the MLLM proposes 80 categories down to window panes, frames, sills and pediments, and 434 of the 794 relations are \pred{part of} relations from a pane to its window, its facade and its building. For the flooded area, the graph relates the water to each of the 111 other objects through a scale of predicates that the MLLM chose itself, such as \pred{does not reach}, \pred{reaches base} and \pred{reaches wheels}. Even the default prompt yields 80 and 127 nodes for the two images (\cref{sec:supp-examples}). This level of detail, obtained without a single annotated facade or flood image, suggests uses in the reconstruction of 3D city models and in flood analysis for emergency response, where building architecture and aerial views differ between cities and a trained model may need new annotations for each. We ablate different system-prompting strategies for this setting in \cref{sec:supp-examples}.

\section{Conclusion}
\label{sec:conclusion}

We presented \ours, a geometry-guided approach for open-vocabulary scene graph generation without task-specific training. Frozen foundation models propose the categories, segment them and predict the relations, while explicit operations compute everything that can be measured on the pixel masks. Geometry guides the MLLM before it answers, through disjoint regions, a marked image and pairs suggested from contact and size-relative gaps. A deterministic graph stage then keeps one predicate per ordered pair and adds the converses of symmetric relations. With GPT-6.1~Sol, \ours achieves 27.8 \RK{100} and 26.0 \mRK{100} in SGDet on PSG, marking a new state of the art for task-specific training-free approaches, 12.1 and 8.6 points above the previous best, and exceeds two of four approaches that fine-tune an MLLM on scene graphs. The suggested pairs alone add 2.9 points \RK{100} in PredCls, and PSG training statistics given as context in the system prompt raise SGDet to 32.3 \RK{100} without any weight update.

While avoiding task-specific training, relying on frozen foundation models entails two practical trade-offs, namely that the strongest results require a commercial MLLM and that pretraining exposure to benchmark images cannot be ruled out (\cref{sec:supp-exposure}).

{
    \small
    \bibliographystyle{ieeenat_fullname}
    \bibliography{main}
}

\clearpage
\maketitlesupplementary
\appendix
\setcounter{figure}{0}
\setcounter{table}{0}
\renewcommand{\thefigure}{S\arabic{figure}}
\renewcommand{\thetable}{S\arabic{table}}
\setcounter{topnumber}{4}\setcounter{dbltopnumber}{4}\setcounter{totalnumber}{6}
\renewcommand{\topfraction}{0.9}\renewcommand{\dbltopfraction}{0.9}
\renewcommand{\textfraction}{0.07}
\renewcommand{\floatpagefraction}{0.75}\renewcommand{\dblfloatpagefraction}{0.75}

This supplement gives the full comparison on PSG (\cref{sec:supp-full}), details of the evaluation (\cref{sec:supp-eval}) and of the implementation (\cref{sec:supp-impl}), the comparisons made during development (\cref{sec:supp-dev}), two extensions that we studied and did not keep (\cref{sec:supp-ext}), further results (\cref{sec:supp-more}), examples without a benchmark vocabulary (\cref{sec:supp-examples}) and a note on benchmark exposure (\cref{sec:supp-exposure}).

\section{Full comparison on PSG}
\label{sec:supp-full}

\Cref{tab:supp-full} extends \cref{tab:main} with the supervised specialist models, grouped as in \cref{sec:fair}. Only the first group of approaches fits no parameter to scene graph annotations. The other groups, the fine-tuned MLLMs and the supervised specialists with a closed or an open vocabulary, are trained on such annotations, either by fine-tuning a general MLLM or by training a model built for the task.

\begin{table*}[t]
  \centering
  \caption{Full comparison on PSG in percent, with PredCls and SGDet side by side and the approaches grouped by vocabulary and training. R is recall and mR is mean recall over the predicate classes. A dash means not reported, and a paper that gives a single $K$ appears under $K=100$. Bold marks the best value among the rows that are matched on masks on the PSG test split. The values of IMP, MOTIFS, VCTree, GPS-Net, PSGTR and PSGFormer are those of the PSG benchmark paper~\cite{yang2022psg}. Trained rows may rank several predicates per object pair, while \ours keeps one~\cite{lorenz2024fair}. \mk{b}~Matched on boxes. \mk{v}~Validation split. \mk{t}~Test set of its own split with 1,000 images. \mk{r}~As reported by Feng \etal~\cite{feng2026sggr3}. \mk{k}~$K$ not stated.}
  \label{tab:supp-full}
  \small
  \setlength{\tabcolsep}{3.4pt}
  \resizebox{\textwidth}{!}{%
  \begin{tabular}{@{}l ccc ccc c ccc ccc@{}}
    \toprule
     & \multicolumn{6}{c}{Predicate Classification (PredCls)} & & \multicolumn{6}{c}{Scene Graph Detection (SGDet)} \\
    \cmidrule(lr){2-7}\cmidrule(l){9-14}
    Approach & \RK{20} & \RK{50} & \RK{100} & \mRK{20} & \mRK{50} & \mRK{100} & & \RK{20} & \RK{50} & \RK{100} & \mRK{20} & \mRK{50} & \mRK{100} \\
    \midrule
    \multicolumn{14}{@{}l}{\textit{Multimodal LLMs, \textbf{no} supervised fine-tuning on scene graph annotations}} \\
    Qwen2-VL 7B, untuned~\cite{chen2025r1sgg}\mk{b,k} & \nr & \nr & \nr & \nr & \nr & \nr & & \nr & \nr & 3.18 & \nr & \nr & 4.33 \\
    OwSGG, Qwen2-VL 72B~\cite{dutta2025owsgg}\mk{b,v} & \nr & \nr & \nr & \nr & \nr & \nr & & 7.36 & 10.68 & 13.98 & 7.22 & 10.49 & 13.67 \\
    Qwen2.5-VL 32B, untuned~\cite{feng2026sggr3}\mk{b} & \nr & \nr & \nr & \nr & \nr & \nr & & \nr & \nr & 15.69 & \nr & \nr & 17.38 \\
    \base, Gemma~4 31B~\cite{neurosgg2026} & 24.3 & 24.5 & 24.5 & 14.2 & 14.3 & 14.3 & & 12.7 & 12.7 & 12.7 & 9.0 & 9.0 & 9.0 \\
    \base, Qwen~3.6 35B~\cite{neurosgg2026} & 30.3 & 30.5 & 30.5 & 20.5 & 20.6 & 20.6 & & 15.7 & 15.7 & 15.7 & 12.3 & 12.3 & 12.3 \\
    \rowcolor{oursrow} \ours, Gemma~4 31B (ours) & 35.47 & 38.31 & 38.38 & 16.16 & 17.20 & 17.22 & & 19.60 & 20.13 & 20.16 & 9.99 & 10.17 & 10.17 \\
    \rowcolor{oursrow} \ours, Qwen~3.8 27B (ours) & 39.43 & 40.30 & 40.31 & 27.68 & 28.03 & 28.03 & & 21.82 & 22.02 & 22.03 & 19.25 & 19.35 & 19.35 \\
    \rowcolor{oursrow} \ours, GPT-6.1~Sol (ours) & 40.90 & 46.99 & 48.25 & 28.74 & 35.53 & 37.62 & & 25.15 & 27.51 & 27.78 & 23.77 & 25.89 & 26.02 \\
    \midrule
    \multicolumn{14}{@{}l}{\textit{Multimodal LLMs, supervised fine-tuning on scene graph annotations}} \\
    ASMv2 13B~\cite{wang2024asmv2}\mk{b,r} & \nr & \nr & \nr & \nr & \nr & \nr & & \nr & \nr & 14.80 & \nr & \nr & 11.80 \\
    LLaVA-SpaceSGG 13B~\cite{xu2025spacesgg}\mk{b,r} & \nr & \nr & \nr & \nr & \nr & \nr & & \nr & \nr & 15.40 & \nr & \nr & 13.20 \\
    R1-SGG 7B~\cite{chen2025r1sgg}\mk{b,k} & \nr & \nr & \nr & \nr & \nr & \nr & & \nr & \nr & 43.48 & \nr & \nr & 33.71 \\
    SGG-R\textsuperscript{3} 3B~\cite{feng2026sggr3}\mk{b} & \nr & \nr & \nr & \nr & \nr & \nr & & \nr & \nr & 52.49 & \nr & \nr & 44.30 \\
    \midrule
    \multicolumn{14}{@{}l}{\textit{Closed vocabulary, supervised training on PSG}} \\
    IMP~\cite{xu2017scene} & 31.90 & 36.80 & 38.90 & 9.55 & 10.90 & 11.60 & & 16.50 & 18.20 & 18.60 & 6.52 & 7.05 & 7.23 \\
    MOTIFS~\cite{zellers2018neural} & 44.90 & 50.40 & 52.40 & 20.20 & 22.10 & 22.90 & & 20.00 & 21.70 & 22.00 & 9.10 & 9.57 & 9.69 \\
    VCTree~\cite{tang2019learning} & 45.30 & 50.80 & 52.70 & 20.50 & 22.60 & 23.30 & & 20.60 & 22.10 & 22.50 & 9.70 & 10.20 & 10.20 \\
    GPS-Net~\cite{lin2020gpsnet} & 31.50 & 39.90 & 44.70 & 13.20 & 16.40 & 18.30 & & 17.80 & 19.60 & 20.10 & 7.03 & 7.49 & 7.67 \\
    PSGTR~\cite{yang2022psg} & \nr & \nr & \nr & \nr & \nr & \nr & & 28.40 & 34.40 & 36.30 & 16.60 & 20.80 & 22.10 \\
    PSGFormer~\cite{yang2022psg} & \nr & \nr & \nr & \nr & \nr & \nr & & 18.00 & 19.60 & 20.10 & 14.80 & 17.00 & 17.60 \\
    Pair-Net, ResNet-50~\cite{wang2024pairnet} & \nr & \nr & \nr & \nr & \nr & \nr & & 29.60 & 35.60 & 39.60 & 24.70 & 28.50 & 30.60 \\
    HiLo, ResNet-50~\cite{zhou2023hilo} & \nr & \nr & \nr & \nr & \nr & \nr & & 34.10 & 40.70 & 43.00 & 23.70 & 30.30 & 33.10 \\
    DSGG, ResNet-50~\cite{dsgg_2024} & \nr & \nr & \nr & \nr & \nr & \nr & & 32.70 & 42.80 & 50.00 & 30.80 & 38.80 & 43.40 \\
    USG-Par, PSG only, OpenCLIP~\cite{wu2025usg} & \nr & \nr & \nr & \nr & \nr & \nr & & 35.70 & 44.60 & 51.30 & 29.90 & \best{40.90} & 42.70 \\
    \midrule
    \multicolumn{14}{@{}l}{\textit{Open vocabulary, supervised training on PSG}} \\
    PGSG~\cite{li2024pixels}\mk{b,t} & \nr & \nr & \nr & \nr & \nr & \nr & & \nr & 32.70 & 33.40 & \nr & 20.90 & 22.10 \\
    OpenPSG, trained on base relations~\cite{zhou2024openpsg} & 45.10 & 55.50 & 61.50 & 29.10 & 38.70 & 46.00 & & 25.90 & 31.60 & 36.70 & 20.90 & 24.00 & 25.40 \\
    OpenPSG, closed set~\cite{zhou2024openpsg} & \best{55.10} & \best{70.60} & \best{79.30} & \best{39.20} & \best{53.80} & \best{63.80} & & \best{38.10} & \best{46.80} & \best{52.00} & \best{32.30} & \best{40.90} & \best{50.10} \\
    \bottomrule
  \end{tabular}}
\end{table*}

In line with the main paper, within the training-free group \ours is ahead of all earlier approaches, although it is matched on masks and they are matched on bounding boxes. The supervised groups contain both models that \ours surpasses in mean recall and models that are far ahead, with up to 50.1 \mRK{100} in SGDet. In PredCls, \ours with Qwen~3.8 or GPT-6.1~Sol exceeds the \mRK{100} of all four classical models that report this task, and with GPT-6.1~Sol it stays below MOTIFS and VCTree in \RK{100} by about 4 points. The fine-tuned MLLMs span the whole range, from ASMv2 and LLaVA-SpaceSGG, which are tuned on general relation corpora and lie below \ours, to R1-SGG and SGG-R\textsuperscript{3}, which are tuned on PSG training graphs and lie at the level of the best approaches.

\FloatBarrier
\section{Evaluation details}
\label{sec:supp-eval}

\paragraph{Two evaluators.}
We score the same predictions with two evaluators, the official PSG evaluator from the code base of the PSG benchmark~\cite{yang2022psg}, because published PSG results use it, and with Fair PSGG~\cite{lorenz2024fair}, which matches each annotated entity to at most one predicted node and thus removes credit for duplicate masks. Since the regions of \ours are disjoint, this changes little (\cref{tab:supp-fair}). The two evaluators also differ in how they count annotated relations that are listed twice, in whether an IoU of exactly 0.5 counts, and in how they order relations with equal scores.

\begin{table}[t]
  \centering
  \caption{\ours on the PSG test split under two evaluators, as \RK{100} / \mRK{100} in percent.}
  \label{tab:supp-fair}
  \small
  \setlength{\tabcolsep}{4pt}
  \begin{tabular}{@{}llcc@{}}
    \toprule
    Task & Backbone & PSG evaluator & Fair PSGG \\
    \midrule
    PredCls & GPT-6.1~Sol & 48.25 / 37.62 & 48.89 / 37.63 \\
    PredCls & Qwen~3.8 27B & 40.31 / 28.03 & 41.02 / 28.04 \\
    PredCls & Gemma~4 31B & 38.38 / 17.22 & 39.01 / 17.22 \\
    SGDet & GPT-6.1~Sol & 27.78 / 26.02 & 28.39 / 26.03 \\
    SGDet & Qwen~3.8 27B & 22.03 / 19.35 & 22.68 / 19.35 \\
    SGDet & Gemma~4 31B & 20.16 / 10.17 & 20.67 / 10.18 \\
    \bottomrule
  \end{tabular}
\end{table}

\paragraph{Test split and failures.}
The PSG test split has 2,186 entries for 2,170 images (16 images appear twice with separate annotations), of which the 2,177 entries with annotated relations are scored. Each image is run once, and an image whose proposal call or relation call fails after the single repair request, or runs into the timeout, has no graph and counts as zero. This happened only with Gemma~4, for 14 images in SGDet and 14 images in PredCls, while Qwen~3.8 and GPT-6.1~Sol completed every image in both tasks. A completed image can still have an empty graph, either because SAM~3 found no object or because the MLLM stated no relation, which occurs only in SGDet. Together with the failed images, 38 images have no relation with Gemma~4, 15 with Qwen~3.8 and 9 with GPT-6.1~Sol, which is less than 2\,\% of the test entries in every run.

\paragraph{Ranking of derived relations.}
Relations that the symmetry closure adds rank after all stated relations of an image (\cref{sec:graph}). We introduced this rule after the first test run, GPT-6.1~Sol in SGDet, for the conceptual reason that an inferred converse should not take one of the top $K$ places from a relation that the model stated. The rule changes only the order in which the relations of a graph are written out, not what the model states. Among themselves, the derived relations keep the order of the relations they come from. A derived relation can therefore only take a place among the first $K$ that no stated relation needs, and the closure cannot lower recall or mean recall at any $K$. This holds for every final run, where no image, cutoff or predicate scores lower with the closure. On that initial run it raised \RK{100} from 27.68 to 27.78 and \mRK{100} from 25.81 to 26.02. All other runs were exported with the rule from the start.

\paragraph{Decoding.}
On PSG the two local backbones decode at temperature 0 without a fixed seed, and GPT-6.1~Sol uses the default settings of its provider with the highest reasoning effort and an output limit of 64,000 tokens. To measure the variation between runs, the final prompt was repeated five times with Qwen~3.8 in PredCls on the 400 development images, with the model unloaded before each run and loaded again by its first request. All five runs completed every image at the first attempt and gave the same scores, 42.79 \RK{100} and 21.40 \mRK{100}, with the same 820,413 output tokens. The answers were identical for 399 of the 400 images, and the one difference is a single confidence of 0.7 instead of 0.8 in an image with 18 relations, which cannot change a score. With the server and settings of the final runs, the local runs are therefore reproducible.

\paragraph{VG150.}
The VG150 runs use SGDet on the 3,000 images of the VG150 test split with the subset used by \base~\cite{neurosgg2026}. A predicted relation matches when its three labels agree and the boxes around both masks overlap the annotated boxes with an IoU of at least 0.5. In a check on 100 VG150 images of the subset used by \base~\cite{neurosgg2026} at temperature 0, Qwen~3.6 fell into repetition loops until the timeout on 19 of them, and on the full test subset raising the temperature to 1 reduced such loops to 1. \Cref{tab:supp-vg} lists all VG150 results.

\begin{table}[t]
  \centering
  \caption{VG150 results in SGDet on the same 3,000 test images, in percent.}
  \label{tab:supp-vg}
  \small
  \begin{tabular}{@{}llcc@{}}
    \toprule
    Approach & Backbone & \RK{100} & \mRK{100} \\
    \midrule
    \base~\cite{neurosgg2026} & Gemma~4 31B & 3.94 & 2.72 \\
    \base~\cite{neurosgg2026} & Qwen~3.6 35B & 4.12 & 2.66 \\
    \rowcolor{oursrow} \ours & Gemma~4 31B & 7.48 & 5.39 \\
    \rowcolor{oursrow} \ours & Qwen~3.6 35B & 5.90 & 5.58 \\
    \rowcolor{oursrow} \ours & Qwen~3.8 27B & \best{8.66} & \best{6.25} \\
    \bottomrule
  \end{tabular}
\end{table}

\FloatBarrier
\section{Implementation details}
\label{sec:supp-impl}

\begin{figure}[t]
  \centering
  \includegraphics[width=\linewidth]{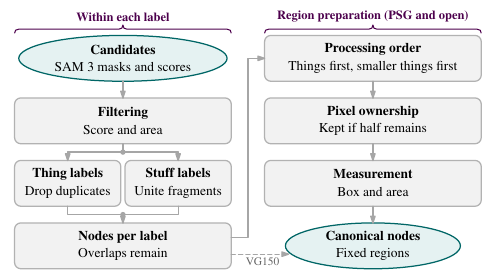}
  \caption{Canonicalization, step 3 of \ours, from the candidates of SAM~3 to the canonical nodes. It first processes each label separately and then prepares the regions of the retained nodes. The right column shows the region preparation of PSG and of the open-vocabulary setting, while VG150 keeps overlapping regions. In PredCls the annotated segments replace the node stage. Colors denote neural prediction (blue), explicit operation (gray), logical derivation (orange), and input/output (teal).}
  \label{fig:supp-stage-nodes}
\end{figure}

\begin{figure}[t]
  \centering
  \includegraphics[width=\linewidth]{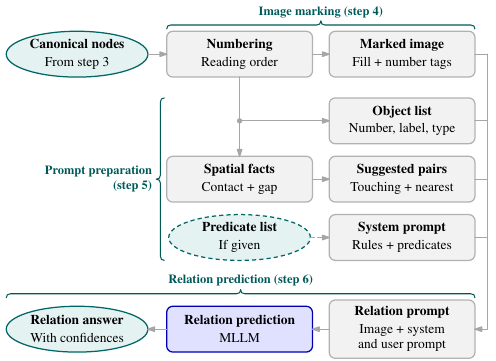}
  \caption{The relation prompt, steps 4 to 6 of \ours. Explicit steps number the canonical nodes and turn them into the marked image \cite{yang2023som}, the object list and the suggested pairs, which enter one prompt to the MLLM together with the system prompt. The system prompt lists the predicates of the vocabulary, except in the open-vocabulary setting, where the MLLM names relations freely. Colors denote neural prediction (blue), explicit operation (gray), and input/output (teal).}
  \label{fig:supp-stage-request}
\end{figure}

\begin{figure}[t]
  \centering
  \includegraphics[width=\linewidth]{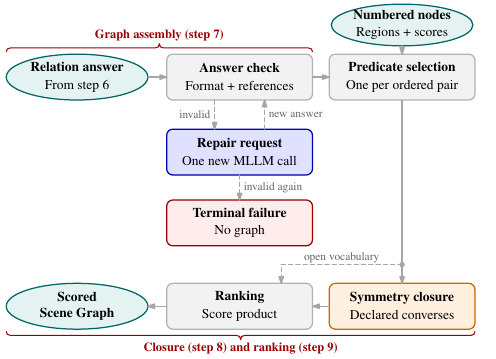}
  \caption{Steps 7 to 9 of the approach, from the answer to the scored graph. An invalid answer gets one repair request, and a second failure leaves the image without a graph. The symmetry closure adds converses only for the predicates that a vocabulary declares symmetric, so the open-vocabulary setting skips it. Derived relations rank after every stated relation. Colors denote neural prediction (blue), explicit operation (gray), logical derivation (orange), terminal failure (bordeaux red) and input/output (teal).}
  \label{fig:supp-stage-graph}
\end{figure}

\paragraph{Stages in detail.}
\Cref{fig:supp-stage-nodes,fig:supp-stage-request,fig:supp-stage-graph} show the three stages of \cref{fig:pipeline} in more detail.

\paragraph{Constants.}
\Cref{tab:supp-const} lists all constants of the approach, which were set by hand, kept fixed for all vocabularies and backbones and never fitted to scene graph annotations. The score threshold of SAM~3 was chosen on the development set, where 0.5 gave the highest node F1 among the thresholds from 0.1 to 0.5 (\cref{tab:supp-cutoff}, ablation study) and coincides with the default of the official implementation. Lower thresholds raise node recall by up to 2.6 points and the share of annotated relations with both endpoints matched by up to 2.7 points, but cost up to 30 points of node precision, and higher thresholds were not run. The mask threshold stays at the SAM~3 default of 0.5 and was not tuned, since it sets how far a mask extends and not whether an object is found. A minimum area of 50 or 100 pixels removed annotated matches, where varying the minimum area and the two duplicate thresholds barely changed node F1.

\begin{table}[t]
  \centering
  \caption{Constants of \ours.}
  \label{tab:supp-const}
  \small
  \begin{tabular}{@{}lc@{}}
    \toprule
    Constant & Value \\
    \midrule
    SAM~3 score threshold & 0.5 \\
    Mask probability threshold & 0.5 \\
    Minimum mask area & 25 pixels \\
    Duplicate IoU, \cref{eq:suppress} & 0.55 \\
    Duplicate containment, \cref{eq:suppress} & 0.85 \\
    Kept share of a mask, half rule & 0.5 \\
    Fill opacity of the marks & 20\,\% \\
    Contact distance & 1.5 pixels \\
    Bounds of the gap $\gamma$ for near and far & 1 and 2 \\
    Repair requests per call & 1 \\
    Request timeout, local models & 300 s \\
    Request timeout, GPT-6.1~Sol & 1,800 s \\
    \bottomrule
  \end{tabular}
\end{table}

\paragraph{Symmetry closure.}
The converses of \cref{eq:closure} are derived by an answer set program in clingo~\cite{gebser2019clingo} with the two rules
\begin{Verbatim}[fontsize=\footnotesize,xleftmargin=4pt]
asserted(A,P,B) :- edge(_,A,P,B).
converse(E,B,P,A) :- edge(E,A,P,B),
    symmetric(P), A != B,
    not asserted(B,P,A).
\end{Verbatim}
The facts \texttt{edge} hold the stated relations with their identifiers, and \texttt{symmetric} holds the declared symmetric predicates of the vocabulary. A derived converse is added to the graph only if the model stated no relation on its ordered pair.

\paragraph{Queries for composite labels.}
PSG stuff labels are identifiers and not phrases that a segmenter understands. SAM~3 finds nothing for \pred{sky-other-merged} but finds the sky for \pred{sky}. Each such label is therefore queried by an everyday name, for example \pred{wooden floor} for \pred{floor-wood}, \pred{window} for \pred{window-other} and \pred{building} for \pred{building-other-merged}. The clipped VG150 labels \pred{jean}, \pred{pant} and \pred{short} are queried as \pred{jeans}, \pred{pants} and \pred{shorts}, while the node always keeps the original label.

\paragraph{Relation prompt.}
The system prompt of the PSG relation prompt reads as follows, in the form that \cref{sec:request} describes. The reported runs listed two further fields for each object, bbox\_xyxy (the box) and centroid\_xy (the center of the region), which the system prompt explained at the end of its paragraph on the object list. Text in angle brackets is filled in by the code.

\begin{quote}
\footnotesize
You describe how the numbered objects in an image relate to each other.

The image shows the objects that were found in it. $\langle$description of the marks$\rangle$ The colours only mark the objects; they are not the objects' real colours.

Each object in the object list has: object\_id, the number on the object's tag; label, what the object is; node\_type, thing (a separate object) or stuff (a region without a count).

Allowed predicates: $\langle$the 56 PSG predicates$\rangle$

Rules:\\
-- A relation reads as a sentence: subject, predicate, object. Direction matters.\\
-- Use only the object\_ids in the object list, and never relate an object to itself.\\
-- Consider every pair, including pairs with background regions.\\
-- Use only the allowed predicates, exactly as written.\\
-- confidence (0.0 to 1.0): how sure you are that the relation holds.\\
-- evidence: a few words on what in the image shows the relation.\\
-- predicate\_vocabulary: every predicate you used, once each.\\
-- Give at most one relation per ordered pair (subject, object): the most specific allowed predicate that the image shows; use a more general one only if the image does not show a more specific one.\\
-- List every relation the image shows. Leave out pairs whose relation the image does not show. If there is none, return an empty relations list.

Answer format: $\langle$JSON schema$\rangle$
\end{quote}

The user prompt holds the object list, the suggested pairs of \cref{fig:pairs}d and the following two sentences. ``The lists above cannot show every related pair: they hold only pairs whose regions meet and each object's nearest neighbour. Check the image for relations between objects that are not listed, and include them.'' It closes with the task in one line. In the open-vocabulary setting the same prompts are used without the predicate list, and the rule on predicates asks for short lowercase predicates instead.

\FloatBarrier
\section{Ablations and development comparisons}
\label{sec:supp-dev}

\paragraph{Ablations on the test split.}
\Cref{tab:supp-pairs,tab:supp-closure} give the ablations of \cref{tab:ablation} with all cutoffs, on the PSG test split with the official evaluator, scoring the 2,177 entries with annotated relations and counting a missing or empty graph as zero. Each difference comes with its 95\,\% confidence interval over the test images, the range in which it would be expected to lie if other test images had been drawn. The intervals come from a paired percentile bootstrap over the test entries with 10,000 resamples and a fixed seed. Each resample draws entries with replacement and uses the same draw for both runs, and mean recall is recomputed from the per-predicate hits and counts of the drawn entries. The intervals cover the choice of test images and not the variation between runs (\cref{sec:supp-eval}). The run without suggested pairs removes the block of suggested pairs and the two sentences on the incomplete lists from the user prompt, and keeps the system prompt, the image and the answer format of the final prompt. Of the 13,322 annotated triplets, 89.9\,\% lie on suggested pairs. Showing the pairs matches 416 more triplets on these pairs and 5 fewer on all other pairs. The symmetry closure is measured on the saved graphs of the final runs, scored once with and once without the derived converses, so no model is called again. No image has a lower recall with the closure at any $K$.

\begin{table*}[t]
  \centering
  \caption{Ablation of the suggested pairs, Qwen~3.8, PredCls, PSG test split, in percent and points. Relations per graph include the derived converses and are counted over all 2,186 entries.}
  \label{tab:supp-pairs}
  \small
  \setlength{\tabcolsep}{4pt}
  \begin{tabular}{@{}lccccccc@{}}
    \toprule
     & \multicolumn{3}{c}{\RK{$K$}} & \multicolumn{3}{c}{\mRK{$K$}} & Relations \\
    \cmidrule(lr){2-4}\cmidrule(lr){5-7}
    Run & 20 & 50 & 100 & 20 & 50 & 100 & per graph \\
    \midrule
    Final & 39.43 & 40.30 & 40.31 & 27.68 & 28.03 & 28.03 & 14.37 \\
    Without suggested pairs & 37.04 & 37.38 & 37.38 & 26.34 & 26.70 & 26.70 & 11.12 \\
    Difference & $-2.39$ & $-2.92$ & $-2.93$ & $-1.34$ & $-1.34$ & $-1.34$ & $-3.25$ \\
    95\,\% interval & {\scriptsize$[-3.05,-1.74]$} & {\scriptsize$[-3.57,-2.26]$} & {\scriptsize$[-3.57,-2.27]$} & {\scriptsize$[-3.13,+0.46]$} & {\scriptsize$[-3.21,+0.55]$} & {\scriptsize$[-3.21,+0.55]$} & \\
    \bottomrule
  \end{tabular}
\end{table*}

\begin{table*}[t]
  \centering
  \caption{Contribution of the symmetry closure, in points, as the final graphs scored with the derived converses minus the same graphs scored without them, with the 95\,\% interval of $\Delta$\RK{100}.}
  \label{tab:supp-closure}
  \small
  \setlength{\tabcolsep}{3pt}
  \begin{tabular}{@{}lcccc@{}}
    \toprule
     & \multicolumn{2}{c}{PredCls} & \multicolumn{2}{c}{SGDet} \\
    \cmidrule(lr){2-3}\cmidrule(l){4-5}
    Backbone & $\Delta$\RK{100} & $\Delta$\mRK{100} & $\Delta$\RK{100} & $\Delta$\mRK{100} \\
    \midrule
    Gemma~4 & $+1.96$ {\scriptsize$[+1.70,+2.24]$} & $+0.28$ & $+1.18$ {\scriptsize$[+0.99,+1.38]$} & $+0.16$ \\
    Qwen~3.8 & $+1.77$ {\scriptsize$[+1.52,+2.03]$} & $+0.24$ & $+1.19$ {\scriptsize$[+0.99,+1.39]$} & $+0.17$ \\
    GPT-6.1~Sol & $+0.63$ {\scriptsize$[+0.50,+0.78]$} & $+0.10$ & $+0.42$ {\scriptsize$[+0.30,+0.54]$} & $+0.06$ \\
    \bottomrule
  \end{tabular}
\end{table*}

\paragraph{SGDet without category proposal.}
In this run the category proposal is skipped, and SAM~3 is queried with all 133 PSG labels on every image, while the relation prompt stays the final one. With Qwen~3.8 in SGDet on the full test split, \RK{100} rises by 2.22 points and \mRK{100} by 0.40 points, whose interval includes zero (\cref{tab:supp-noname}). The graphs hold 16.0 relations on average, against 14.3 in the final run. Querying SAM~3 directly thus gives a higher recall, but it needs a fixed list of labels and finds only objects that one of these labels names and are contained in a training dataset. The category proposal is what lets the approach work on images without a given label list, so we keep it. The result comes from a single run on one backbone. The nodes differ between the two runs, so the bootstrap pairs the runs by image.

\begin{table*}[t]
  \centering
  \caption{SGDet on the PSG test split with Qwen~3.8, final approach against a run in which SAM~3 is queried with all 133 PSG labels instead of the proposed categories, in percent and points.}
  \label{tab:supp-noname}
  \small
  \setlength{\tabcolsep}{4pt}
  \begin{tabular}{@{}lcccccc@{}}
    \toprule
     & \multicolumn{3}{c}{\RK{$K$}} & \multicolumn{3}{c}{\mRK{$K$}} \\
    \cmidrule(lr){2-4}\cmidrule(l){5-7}
    Run & 20 & 50 & 100 & 20 & 50 & 100 \\
    \midrule
    Final, with category proposal & 21.82 & 22.02 & 22.03 & 19.25 & 19.35 & 19.35 \\
    Without category proposal & 23.86 & 24.22 & 24.25 & 19.61 & 19.74 & 19.74 \\
    Difference & $+2.05$ & $+2.20$ & $+2.22$ & $+0.36$ & $+0.39$ & $+0.40$ \\
    95\,\% interval & {\scriptsize$[+1.36,+2.74]$} & {\scriptsize$[+1.51,+2.89]$} & {\scriptsize$[+1.53,+2.91]$} & {\scriptsize$[-2.00,+2.82]$} & {\scriptsize$[-1.96,+2.86]$} & {\scriptsize$[-1.96,+2.86]$} \\
    \bottomrule
  \end{tabular}
\end{table*}

\paragraph{PSG-informed prompt.}
The PSG-informed runs add text to the relation prompt that is computed once from the 46,163 entries of the PSG training split outside the development set, so that neither the test split nor the development images are read. For each predicate, the system prompt gives its share of all annotated relations, the share of its relations between regions that meet, and its most frequent subject and object labels, for example ``on (20\,\%; 89\,\%): cup $>$ dining\_table, skis $>$ snow, surfboard $>$ sea, car $>$ road''. The user prompt adds that 10\,\% of the annotated training relations lie between objects that the lists of suggested pairs do not pair, names the predicates for which this happens most often, led by \pred{about to hit}, \pred{looking at} and \pred{pulling}, and asks the model to check the image for them. The objects and masks are the saved nodes of the final runs. The rest of the prompt and all steps after the relation stage are unchanged, and no weight is updated. The text is the same for every image and was fixed before the runs. \Cref{tab:supp-informed} lists the results for Qwen~3.8 and GPT-6.1~Sol, as there is no PSG-informed run with Gemma~4. Each run was made once and at another time than the final run of the same backbone. For Qwen~3.8, repeated runs with the same settings gave identical scores (\cref{sec:supp-eval}), so its difference to the final run comes from the prompt, while the difference for GPT-6.1~Sol, which decodes at the default temperature of its provider, may also contain variation between runs. The gains concentrate on few predicates, with the recall of \pred{over} at $K=100$ rising by 14.81 to 36.81 points and \pred{playing}, which the final runs never match, reaching 29.20 to 32.53\,\%, while the recall of \pred{riding} falls by 9.29 to 14.35 points.

\begin{table*}[t]
  \centering
  \caption{Final and PSG-informed runs on the PSG test split, in percent. The PSG-informed prompt is not part of \ours.}
  \label{tab:supp-informed}
  \small
  \setlength{\tabcolsep}{2.4pt}
  \begin{tabular}{@{}lll cccccc@{}}
    \toprule
     & & & \multicolumn{3}{c}{\RK{$K$}} & \multicolumn{3}{c}{\mRK{$K$}} \\
    \cmidrule(lr){4-6}\cmidrule(l){7-9}
    Task & Backbone & Prompt & 20 & 50 & 100 & 20 & 50 & 100 \\
    \midrule
    PredCls & Qwen~3.8 & Final & 39.43 & 40.30 & 40.31 & 27.68 & 28.03 & 28.03 \\
     & & PSG-informed & 42.75 & 43.86 & 43.91 & 28.38 & 28.86 & 28.86 \\
     & GPT-6.1~Sol & Final & 40.90 & 46.99 & 48.25 & 28.74 & 35.53 & 37.62 \\
     & & PSG-informed & 45.04 & 52.33 & 54.15 & 32.12 & 39.83 & 41.72 \\
    \midrule
    SGDet & Qwen~3.8 & Final & 21.82 & 22.02 & 22.03 & 19.25 & 19.35 & 19.35 \\
     & & PSG-informed & 23.97 & 24.31 & 24.32 & 19.54 & 19.73 & 19.73 \\
     & GPT-6.1~Sol & Final & 25.15 & 27.51 & 27.78 & 23.77 & 25.89 & 26.02 \\
     & & PSG-informed & 28.19 & 31.81 & 32.32 & 25.61 & 29.30 & 29.64 \\
    \bottomrule
  \end{tabular}
\end{table*}

\begin{figure}[t]
  \centering
  \begin{subfigure}[t]{0.32\linewidth}
    \includegraphics[width=\linewidth]{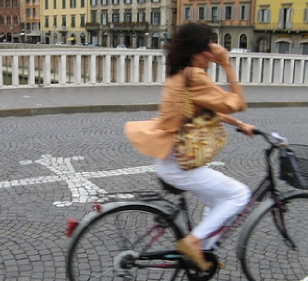}
    \caption{image}
    \label{fig:supp-marks-a}
  \end{subfigure}\hfill
  \begin{subfigure}[t]{0.32\linewidth}
    \includegraphics[width=\linewidth]{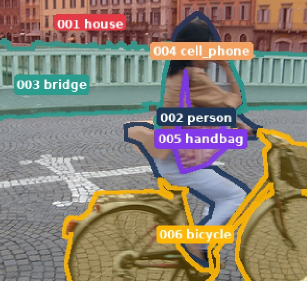}
    \caption{earlier style}
    \label{fig:supp-marks-b}
  \end{subfigure}\hfill
  \begin{subfigure}[t]{0.32\linewidth}
    \includegraphics[width=\linewidth]{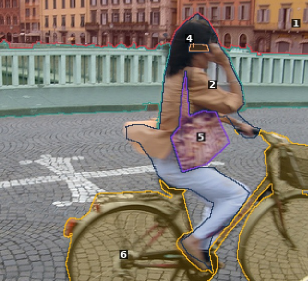}
    \caption{fill with outline}
    \label{fig:supp-marks-c}
  \end{subfigure}

  \medskip
  \begin{subfigure}[t]{0.32\linewidth}
    \includegraphics[width=\linewidth]{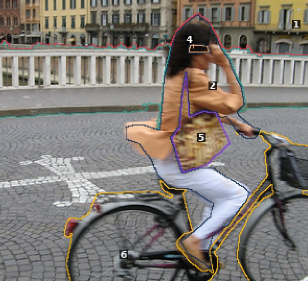}
    \caption{outline}
    \label{fig:supp-marks-d}
  \end{subfigure}\hfill
  \begin{subfigure}[t]{0.32\linewidth}
    \includegraphics[width=\linewidth]{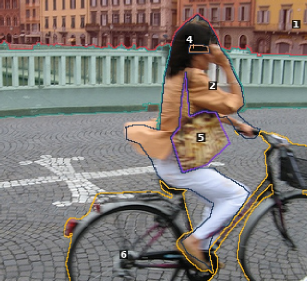}
    \caption{outline, stuff filled}
    \label{fig:supp-marks-e}
  \end{subfigure}\hfill
  \begin{subfigure}[t]{0.32\linewidth}
    \includegraphics[width=\linewidth]{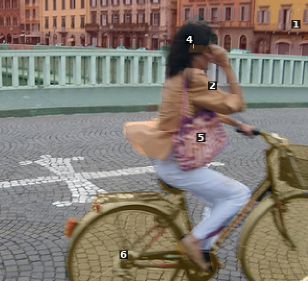}
    \caption{fill without outline}
    \label{fig:supp-marks-f}
  \end{subfigure}
  \caption{The marking styles compared, (a) on a crop of an image of \cref{fig:nodes}. (b) An earlier style with a light fill, a wide outline and tags that carry number and label. (c) Fill with outline. (d) Outline alone. (e) Outlines with the stuff regions filled. (f) Fill without outline, the style of \ours.}
  \label{fig:supp-marks}
\end{figure}

\paragraph{Comparisons on the development set.}
\Cref{tab:supp-dev} summarizes the comparisons on the development set of 400 PSG training images, which each changed one component. Comparisons of the node stage ran in SGDet, and comparisons of the relation prompt ran in PredCls on the same nodes, so that only the prompt differed. \Cref{fig:supp-marks} shows the marking styles. The suggested pairs and the symmetry closure were ablated on the test split, please see above.

\begin{table*}[t]
  \centering
  \caption{Comparisons on the development set. Each row changes one component of the approach.}
  \label{tab:supp-dev}
  \small
  \begin{tabularx}{\textwidth}{@{}p{3.1cm}p{5.2cm}L@{}}
    \toprule
    Component & Compared & Finding \\
    \midrule
    Stuff nodes & union of the fragments of a label against suppression of its overlapping masks & node precision +16.87 and node recall +1.01 points for the union \\
    Marks & five styles (\cref{fig:supp-marks}) & fill without outline is best, +3.00 points \RK{100} over fill with outline (Gemma~4, 291 held-out images) \\
    Category hints & final prompt with and without hints & no measurable difference in PredCls, $-1.29$ points \RK{100} in SGDet with Gemma~4 (compared after the scores were known) \\
    Direction and depth notes & final prompt with and without notes & recall unchanged, statements of \pred{in front of} rise from 998 to 1,230 with Qwen~3.8 \\
    Category proposal & labels chosen by the MLLM against querying all labels & higher node precision and lower node recall for the MLLM choice \\
    Score threshold & 0.1 to 0.5 & 0.5 gives the highest node F1 (\cref{tab:supp-cutoff}) \\
    Minimum area & 25 against 50 and 100 pixels & the larger values remove annotated matches \\
    \bottomrule
  \end{tabularx}
\end{table*}

\begin{table*}[t]
  \centering
  \caption{SAM~3 score threshold on the 400 images of the development set, with 4,646 annotated segments and 2,347 annotated relations. Nodes are counted after region preparation and matched to the annotated segments at a mask IoU of 0.5. Both endpoints is the share of annotated relations whose subject and object are both matched by a node, a measure of node coverage and not of relation prediction. Recall, precision, F1 and both endpoints in percent. The mask threshold is 0.5 in every row, and thresholds above 0.5 were not run. From matched nodes on, the best value of each column is in bold.}
  \label{tab:supp-cutoff}
  \small
  \begin{tabular}{@{}lrrcccc@{}}
    \toprule
    Score threshold & Predicted nodes & Matched nodes & Node recall & Node precision & Node F1 & Both endpoints \\
    \midrule
    0.1 & 11,404 & 2,914 & 62.72 & 25.55 & 36.31 & 53.30 \\
    0.2 & 8,177 & \textbf{3,015} & \textbf{64.89} & 36.87 & 47.02 & \textbf{58.54} \\
    0.3 & 6,809 & 3,014 & 64.87 & 44.26 & 52.62 & 58.50 \\
    0.4 & 5,929 & 2,985 & 64.25 & 50.35 & 56.45 & 57.78 \\
    0.5, final & 5,202 & 2,892 & 62.25 & \textbf{55.59} & \textbf{58.73} & 55.86 \\
    \bottomrule
  \end{tabular}
\end{table*}

\paragraph{Differences from \base.}
Beyond the comparison with identical backbones in \cref{sec:lineage}, \cref{tab:supp-diff} lists how \ours and \base~\cite{neurosgg2026} differ.

\begin{table*}[t]
  \centering
  \caption{Differences between \ours and \base.}
  \label{tab:supp-diff}
  \footnotesize
  \setlength{\tabcolsep}{4pt}
  \begin{tabularx}{\linewidth}{@{}>{\raggedright\arraybackslash}p{1.45cm}LL@{}}
    \toprule
     & \base~\cite{neurosgg2026} & \ours \\
    \midrule
    MLLM calls per image & three (proposal, canonicalization, relations) & two (proposal, relations) \\
    Category proposal & free noun phrases, filtered afterwards & visible things and stuff, chosen from the label lists if given \\
    Canonical\-ization & label map and thresholds set by the MLLM per image & fixed rules, stuff union \\
    Regions & overlapping instance masks & disjoint, smaller things first, half rule \\
    Marks & numbered bounding boxes & mask fill with number tags \\
    Geometry & box features after the answer, optional predicate filter & mask contact and size-relative gap before the answer, as suggested pairs \\
    Predicates per pair & all stated & at most one per ordered pair \\
    Derivation & none & symmetry closure as an answer set program \\
    Ranking & $s_i\,c\,s_j$ & $s_i\,c\,s_j$, derived relations last \\
    \bottomrule
  \end{tabularx}
\end{table*}

\section{Extensions studied and not kept}
\label{sec:supp-ext}

Before the final prompt was fixed, we studied two extensions that add knowledge to the suggested pairs. Neither raised recall in any comparison, and both are off in \ours. We report them because they delimit what explicit knowledge adds on top of contact and gap.

\begin{figure}[t]
  \centering
  \begin{subfigure}{\linewidth}
    \centering
    \includegraphics[width=0.5\linewidth]{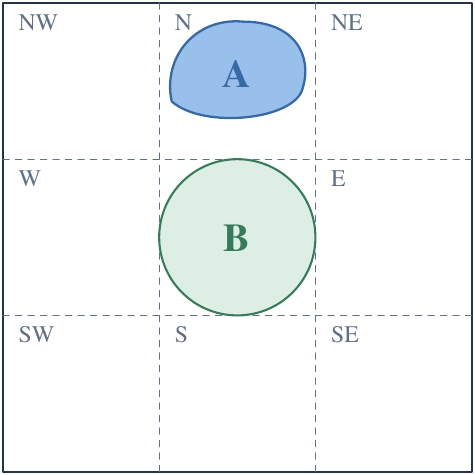}
    \caption{nine tiles around B}
    \label{fig:supp-cube-a}
  \end{subfigure}

  \medskip
  \begin{subfigure}{\linewidth}
    \centering
    \includegraphics[width=0.8\linewidth]{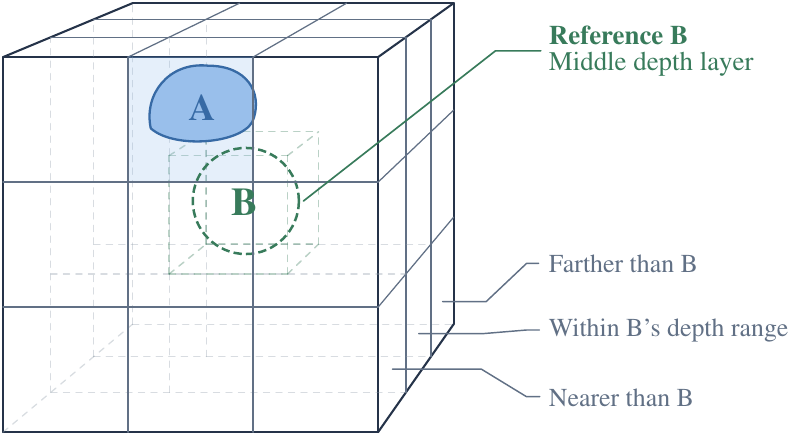}
    \caption{adding depth, 27 cells}
    \label{fig:supp-cube-b}
  \end{subfigure}
  \caption{The direction cube of the studied extension. (a) The extreme pixels of B cut the image into nine tiles. (b) Depth splits each tile into nearer than B, within the depth range of B and farther than B, which gives 27 positions of A relative to B. The cube describes A relative to B qualitatively and is not a 3D reconstruction. It is not part of \ours.}
  \label{fig:supp-cube}
\end{figure}

\paragraph{Direction and depth notes.}
Each suggested pair received a note on where one region lies relative to the other. In the image plane, the extreme pixels of a region B cut the image into nine tiles, and a region A is assigned to a tile when more than half of it lies there (\cref{fig:supp-cube}). A monocular depth map~\cite{lin2025da3} adds whether A is nearer than B, within the depth range of B or farther than B, which gives 27 positions. The notes changed which predicates the MLLM chose, for example with Qwen~3.8, where the statements of \pred{in front of} rose from 998 to 1,230, but recall did not change.

\begin{figure}[t]
  \centering
  \begin{subfigure}[t]{0.32\linewidth}
    \includegraphics[width=\linewidth]{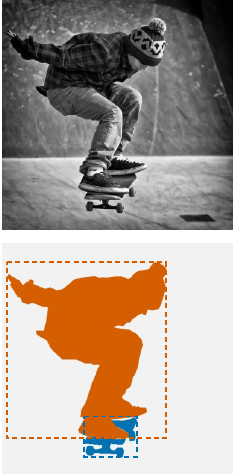}
    \caption{riding, support}
    \label{fig:supp-family-a}
  \end{subfigure}\hfill
  \begin{subfigure}[t]{0.32\linewidth}
    \includegraphics[width=\linewidth]{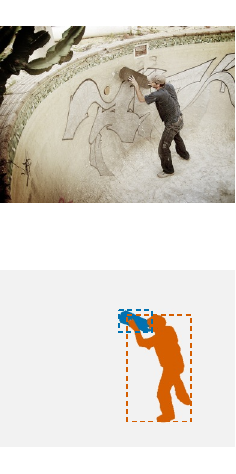}
    \caption{handling}
    \label{fig:supp-family-b}
  \end{subfigure}\hfill
  \begin{subfigure}[t]{0.32\linewidth}
    \includegraphics[width=\linewidth]{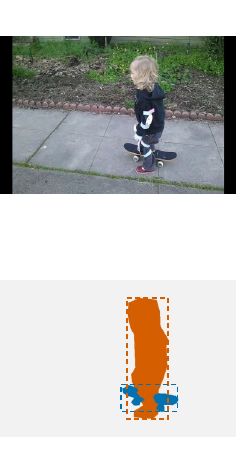}
    \captionsetup{justification=centering}
    \caption{handling, riding, \mbox{support}}
    \label{fig:supp-family-c}
  \end{subfigure}

  \medskip
  \includegraphics[width=\linewidth]{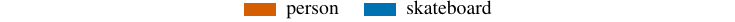}
  \caption{Rules of the studied extension that exclude predicate families from geometry, on three pairs of a person and a skateboard in PredCls. The bottom row shows the two annotated masks with their boxes and the families that remain for the pair. (a) 63\,\% of the board lies below the box of the person, which excludes handling. (b) The person lies 84\,\% below and 88\,\% right of the box of the board, which excludes riding and support. (c) 81\,\% of the person lies above the box of the board, but none of the board lies below the box of the person, so no family is excluded. Images are taken from COCO. (a) K.~Peter Schmidt, CC BY-NC-SA 2.0. (b) mallix, CC BY-NC-ND 2.0, unmodified. (c) Jason White, CC BY-SA 2.0.}
  \label{fig:supp-family}
\end{figure}

\paragraph{Category hints.}
Two tables sort the object classes into groups (animate, holdable, rideable, wearable, rests on, supports) and the predicates into families (support, riding, handling, wearing). The tables were elicited from the MLLM with yes-or-no questions and then frozen. Rules in clingo add a hint to a suggested pair, as a possibility and not as a claim, for example that riding is possible between a person and a skateboard, and where geometry can exclude a entire family of predicates (\cref{fig:supp-family}). The hints made no measurable difference in PredCls, and in SGDet with Gemma~4 they lowered \RK{100} by 1.29 points, although this comparison was added after its scores were known.

\FloatBarrier
\section{Further results}
\label{sec:supp-more}

\begin{figure}[t]
  \centering
  \includegraphics[width=\linewidth]{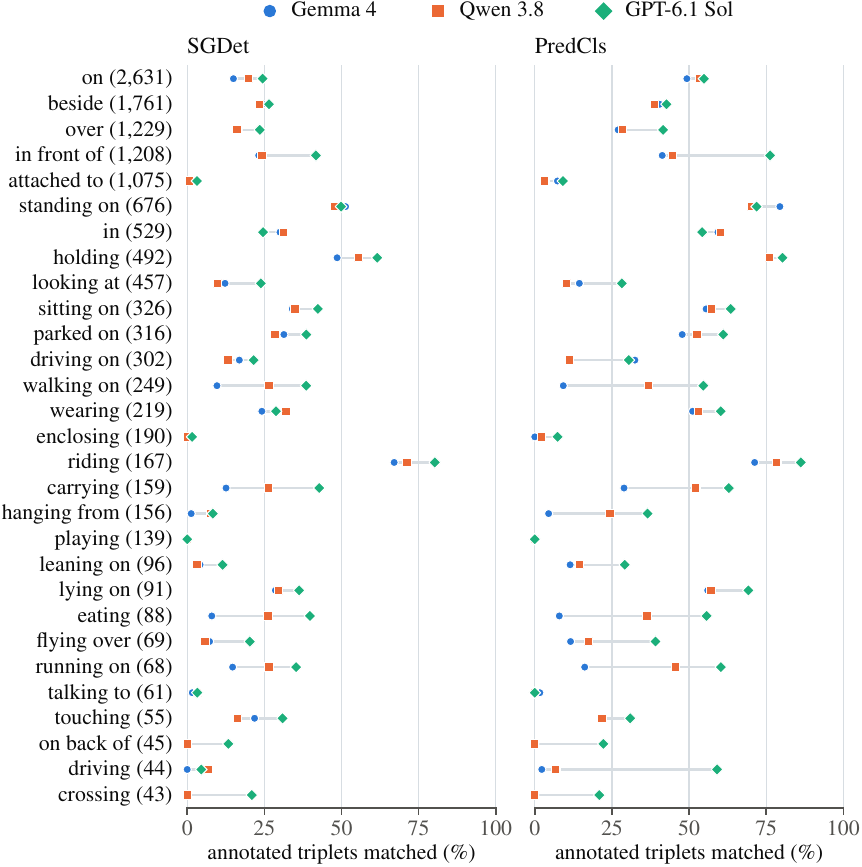}
  \caption{Share of the annotated triplets of each predicate that each backbone matches at $K=100$, for the 29 predicates with at least 40 annotated triplets in the PSG test split. The number of triplets is given in brackets. The line joins the lowest and the highest backbone.}
  \label{fig:predicates}
\end{figure}

\paragraph{Recall per predicate.}
\Cref{fig:predicates} shows for every backbone which share of the annotated triplets of each predicate is matched, which \cref{sec:analysis} discusses.

\begin{figure}[t]
  \centering
  \includegraphics[width=\linewidth]{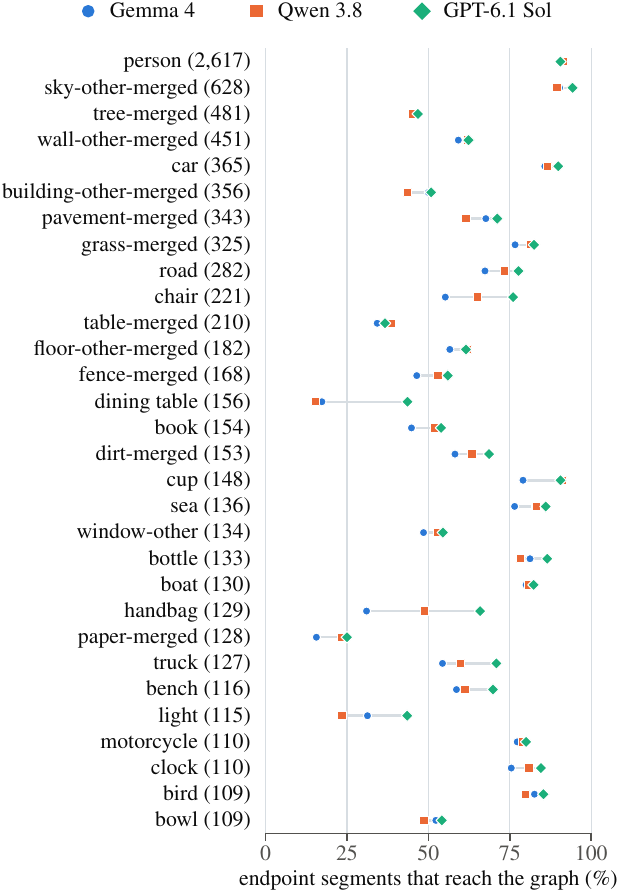}
  \caption{Share of the endpoint segments of each class that becomes a node of the final graph in SGDet, for the 30 classes with the most endpoint segments. The number of segments is given in brackets. The line joins the lowest and the highest backbone.}
  \label{fig:supp-nodes}
\end{figure}

\paragraph{Nodes per class.}
\Cref{fig:supp-nodes} shows which annotated endpoint segments reach the graph in SGDet, where an endpoint segment takes part in at least one annotated relation. A segment that does not become a node makes all of its relations unreachable.

\paragraph{Annotation conventions and output size.}
What a training-free approach can score is limited first by predicates that follow conventions. PSG annotates \pred{person playing skateboard}, where the MLLMs state \pred{riding} or \pred{standing on}, and almost none of the 139 test triplets of \pred{playing} is matched by any backbone (\cref{fig:predicates}). The test split contains 43 triplets \pred{person playing skateboard} in 37 images, the training split 609 in 543 images, counted over all 45,697 entries outside the test split that have annotated relations. For this pair of classes, PSG uses many predicates, among which \pred{playing} leads with 35.0\,\% of the test and 30.6\,\% of the training relations, and the splits differ most in \pred{riding}, with 16.3\,\% of the test but only 3.0\,\% of the training relations. With the final prompt, no backbone states \pred{playing} on any of the 43 test triplets, and all state \pred{riding} on most of them (\cref{tab:supp-skate}). With the PSG-informed prompt, Qwen~3.8 matches 28 and GPT-6.1~Sol 20 of them in PredCls, and 24 and 27 in SGDet.

Second, frequent triplets can carry little information. The triplet \pred{sky over} another region accounts for 11.9\,\% of all annotated relations of the training split and for 79.1\,\% of its \pred{over} relations. In the test split the shares are 5.6\,\% and 62.0\,\%, and \pred{over} is the third most frequent predicate of the test split. The MLLMs rarely state it, and fewer than half of the \pred{over} triplets are matched even in PredCls. Third, recall at $K$ does not measure precision, so an approach that fills all $K$ places is not penalized for relations that are wrong or carry little information, and an approach that states few relations gains nothing from being precise. On average, \ours states 14.3 to 30.8 relations per returned graph, far fewer than the 100 places that are scored (\cref{tab:supp-output}).

\begin{table}[t]
  \centering
  \caption{Predictions of each run across the 43 test triplets labeled \pred{person playing skateboard} within the top-100 relations. \emph{Other} indicates a different predicate predicted for the same ordered pair, while \emph{None} indicates either no predicted relation for the pair or, in SGDet, an undetected object.}
  \label{tab:supp-skate}
  \small
  \setlength{\tabcolsep}{3pt}
  \resizebox{\linewidth}{!}{%
  \begin{tabular}{@{}llccccc@{}}
    \toprule
    Task & Run & \pred{playing} & \pred{riding} & \pred{standing on} & Other & None \\
    \midrule
    PredCls & Gemma~4 & 0 & 31 & 5 & 6 & 1 \\
     & Qwen~3.8 & 0 & 36 & 3 & 4 & 0 \\
     & GPT-6.1~Sol & 0 & 41 & 1 & 1 & 0 \\
     & Qwen~3.8, PSG-informed & 28 & 10 & 2 & 3 & 0 \\
     & GPT-6.1~Sol, PSG-informed & 20 & 16 & 1 & 6 & 0 \\
    \midrule
    SGDet & Gemma~4 & 0 & 26 & 10 & 4 & 3 \\
     & Qwen~3.8 & 0 & 33 & 4 & 4 & 2 \\
     & GPT-6.1~Sol & 0 & 39 & 1 & 1 & 2 \\
     & Qwen~3.8, PSG-informed & 24 & 7 & 7 & 3 & 2 \\
     & GPT-6.1~Sol, PSG-informed & 27 & 8 & 1 & 5 & 2 \\
    \bottomrule
  \end{tabular}}
\end{table}

\begin{table}[t]
  \centering
  \caption{Mean number of relations per returned graph on the PSG test split, including the converses added by the symmetry closure.}
  \label{tab:supp-output}
  \small
  \begin{tabular}{@{}lcc@{}}
    \toprule
    Run & SGDet & PredCls \\
    \midrule
    Gemma~4 & 17.6 & 17.9 \\
    Qwen~3.8 & 14.3 & 14.4 \\
    GPT-6.1~Sol & 30.8 & 30.3 \\
    Qwen~3.8, PSG-informed & 14.8 & 15.2 \\
    GPT-6.1~Sol, PSG-informed & 37.5 & 35.5 \\
    \bottomrule
  \end{tabular}
\end{table}

\begin{figure}[t]
  \centering
  \includegraphics[width=\linewidth]{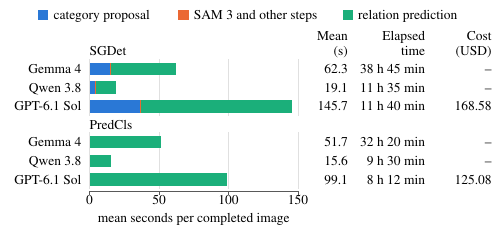}
  \caption{Mean time per completed image, split by stage, with the elapsed time and the cost of each full run on the 2,186 entries of the PSG test split. Costs are estimates from list prices. Category proposal and relation prediction are the two MLLM calls, and SAM~3 with all other steps takes at most about one second per image.}
  \label{fig:supp-time}
\end{figure}

\paragraph{Time and cost.}
\Cref{fig:supp-time} splits the mean time per completed image by stage, and the two MLLM calls take almost all of it. The elapsed time of the commercial model is shorter than its mean time per image suggests, because its requests ran in parallel. In the PSG runs, the local backbones and SAM~3 ran on one workstation with an NVIDIA RTX PRO 6000 Blackwell GPU with 96 GB of memory, an Intel Core Ultra 9 285K processor with 24 cores and 64 GB of main memory. The two runs of GPT-6.1~Sol over the test split, SGDet and PredCls, cost 300 USD in total, which is about 0.07 USD per image and task. The estimates from list prices in \cref{fig:supp-time} add up to 294 USD and agree with this.

\FloatBarrier
\section{Examples without a benchmark vocabulary}
\label{sec:supp-examples}

\begin{figure*}[t]
  \centering
  \includegraphics[width=\textwidth]{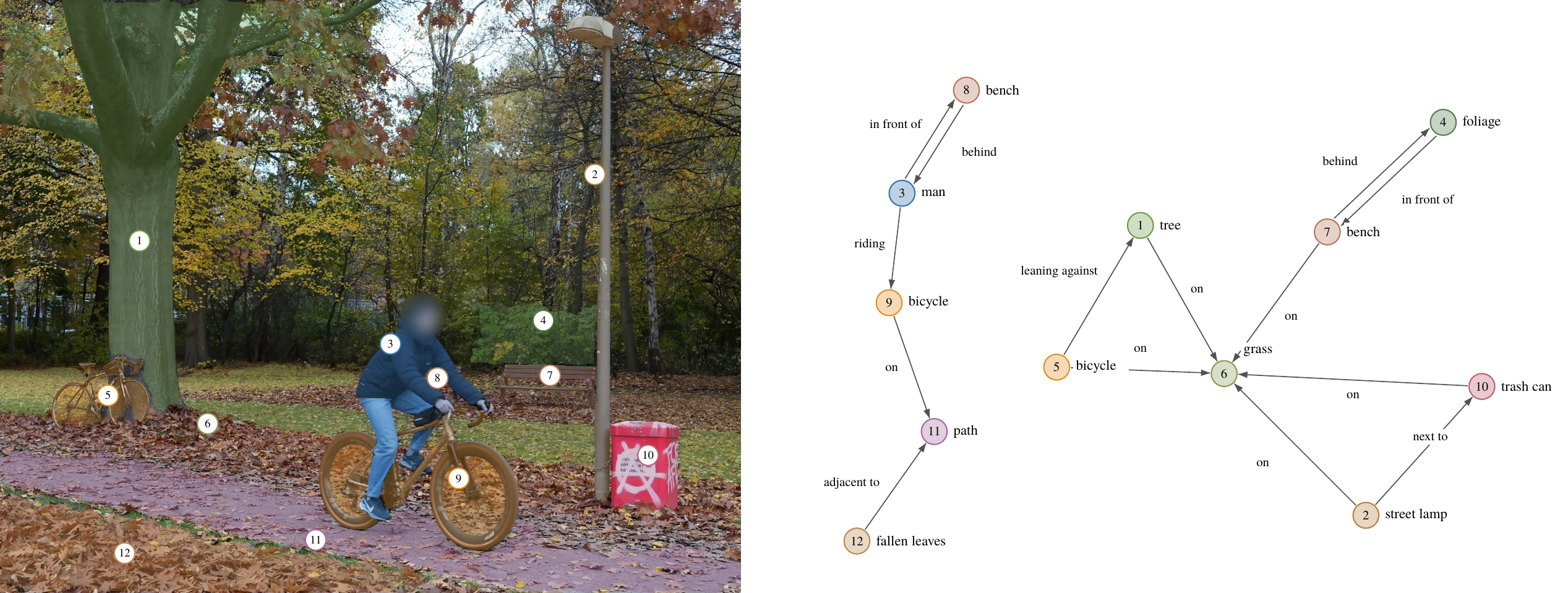}
  \caption{Complete output of \ours in the open-vocabulary setting with Qwen~3.8 for the image of \cref{fig:teaser}, with every node and relation of the saved graph. The MLLM names objects and relations freely.}
  \label{fig:supp-open}
\end{figure*}

\paragraph{Open-vocabulary setting.}
\Cref{fig:supp-open} shows the complete output for the image of \cref{fig:teaser} in the open-vocabulary setting, in which the MLLM chose all names itself. The same image yields 9 nodes and 10 relations with the PSG vocabulary and 29 nodes and 27 relations with the VG150 vocabulary, which also names parts such as wheels, arms and hands.

\paragraph{Guidance by the system prompt.}
In the benchmark settings the system prompt stays neutral on purpose and names no kind of relation, so that the approach is not tuned to what one benchmark annotates, whereas in a domain application the prompt is the control. The user supplies a system prompt and, if needed, a label list, and the system prompt states what the graph should report. No model is trained for this, and no other component changes. On PSG, a system prompt that conveys the annotation conventions of the training split raises \RK{100} by up to 5.9 points (\cref{sec:supp-dev}), which shows how strongly the text alone guides the graph.

Two images from outside the benchmarks illustrate this, the facade \texttt{prague\_000002} of the eTRIMS Image Database~\cite{korc-forstner-tr09-etrims} and image 7599 of the FloodNet validation split~\cite{9460988}, an aerial view of a flooded residential area that we resized to $1500\times1003$ pixels. Each image was run once under three prompts with GPT-6.1~Sol at the highest reasoning effort and SAM~3, which gives the six runs of \cref{tab:supp-domain}. The \emph{default} prompt is the open-vocabulary prompt of \ours without any change, while the \emph{domain} prompt adds one focus paragraph to the system prompt of each of the two calls and gives neither labels nor predicates. The \emph{fixed vocabulary} adds a label list, from which the MLLM chooses the visible labels, and a predicate list with the meaning of each predicate. For the facade, the two focus paragraphs read

\begin{quote}\small
\emph{Category proposal.} Focus on the building facade. Focus on the facade composition, as detailed as possible, with respect to building parts, facade parts, openings, different materials and storeys. Name each whole and each of its parts, with its specific name where it has one, and give one kind of part only one name.

\emph{Relation prompt. Focus on the building facade. Focus on the facade composition, as detailed as possible. First describe which part belongs to which whole, from the building down to its smallest parts, with the predicate part\_of. Relate a part to its nearest whole only. Then describe where the openings lie, what lies above, below and beside what, and which material a part is made of.}
\end{quote}

\noindent and for the flood image they read

\begin{quote}\small
\emph{Category proposal.} Focus on the flooding, as detailed as possible: the water, the objects it has reached and the objects it has not reached. Name whole objects, not their parts.

\emph{Relation prompt.} Focus on the flooding, as detailed as possible: for each object, how far the water has reached it. Describe a relation between two other objects only where it matters for the flooding.
\end{quote}

The facade vocabulary has 35 object labels, 6 materials and the 8 predicates \pred{part of}, \pred{attached to}, \pred{supports}, \pred{made of}, \pred{above}, \pred{below}, \pred{left of} and \pred{right of}. The flood vocabulary has the seven FloodNet classes under the neutral names building, vehicle, tree, pool, water, road and grass, and 7 predicates, of which \pred{clear of}, \pred{reached by}, \pred{partially submerged in} and \pred{submerged in} form a scale of how far the water has reached an object. The two detailed facade runs keep overlapping regions as in the VG150 setting, because a part-whole description needs regions that lie inside each other, and so does the flood run with the fixed vocabulary, while the other three runs use disjoint regions. As in the benchmark runs, the object lists still contained the box and the centroid of each node (\cref{sec:supp-impl}). This qualitative ablation of three prompting strategies shows that the approach runs on other domains without training, but it is not a measurement, since nothing is scored and each run was made once.

\begin{table*}[t]
  \centering
  \caption{The six example runs. \emph{Proposed} counts the categories that the MLLM proposed and \emph{grounded} those for which SAM~3 returned at least one region.}
  \label{tab:supp-domain}
  \small
  \setlength{\tabcolsep}{5pt}
  \begin{tabular}{@{}lllrrrrrr@{}}
    \toprule
    Image & Prompt & Regions & Proposed & Grounded & Nodes & Relations & Predicates & Minutes \\
    \midrule
    Facade & default & disjoint & 20 & 18 & 80 & 262 & 17 & 6.6 \\
    Facade & domain & overlapping & 80 & 46 & 459 & 794 & 13 & 19.9 \\
    Facade & fixed vocabulary & overlapping & 34 & 21 & 298 & 657 & 8 & 10.8 \\
    \midrule
    Flood & default & disjoint & 19 & 14 & 127 & 273 & 12 & 13.2 \\
    Flood & domain & disjoint & 24 & 12 & 112 & 111 & 7 & 11.1 \\
    Flood & fixed vocabulary & overlapping & 7 & 6 & 92 & 96 & 4 & 9.6 \\
    \bottomrule
  \end{tabular}
\end{table*}

\begin{figure*}[t]
  \centering
  \begin{subfigure}[t]{0.243\textwidth}
    \includegraphics[width=\linewidth]{figures/input_facade.jpg}
    \caption{input image}
    \label{fig:supp-facade-a}
  \end{subfigure}\hfill
  \begin{subfigure}[t]{0.243\textwidth}
    \includegraphics[width=\linewidth]{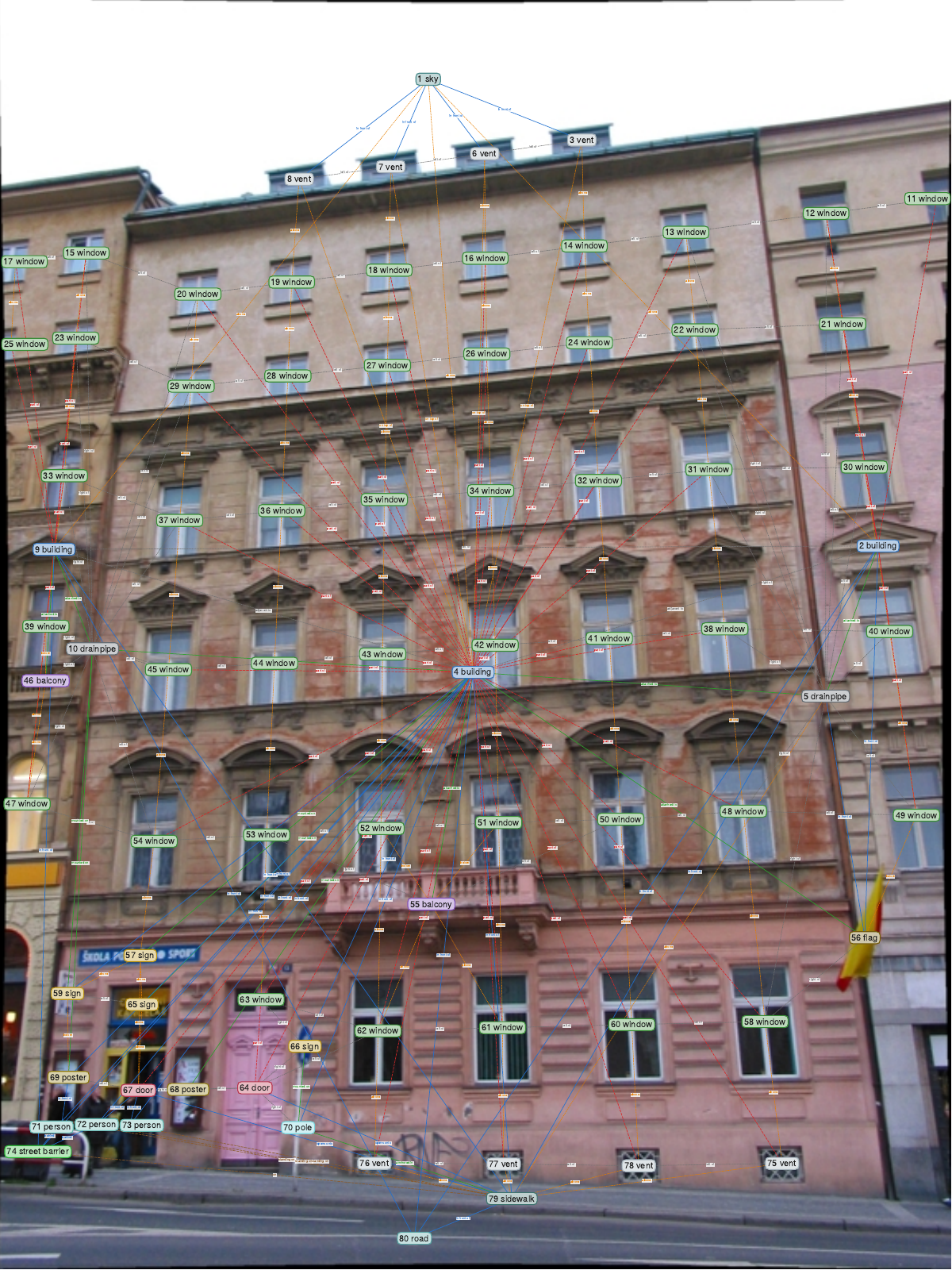}
    \caption{default prompt}
    \label{fig:supp-facade-b}
  \end{subfigure}\hfill
  \begin{subfigure}[t]{0.243\textwidth}
    \includegraphics[width=\linewidth]{figures/graph_on_facade_domain_prompt.pdf}
    \caption{domain prompt}
    \label{fig:supp-facade-c}
  \end{subfigure}\hfill
  \begin{subfigure}[t]{0.243\textwidth}
    \includegraphics[width=\linewidth]{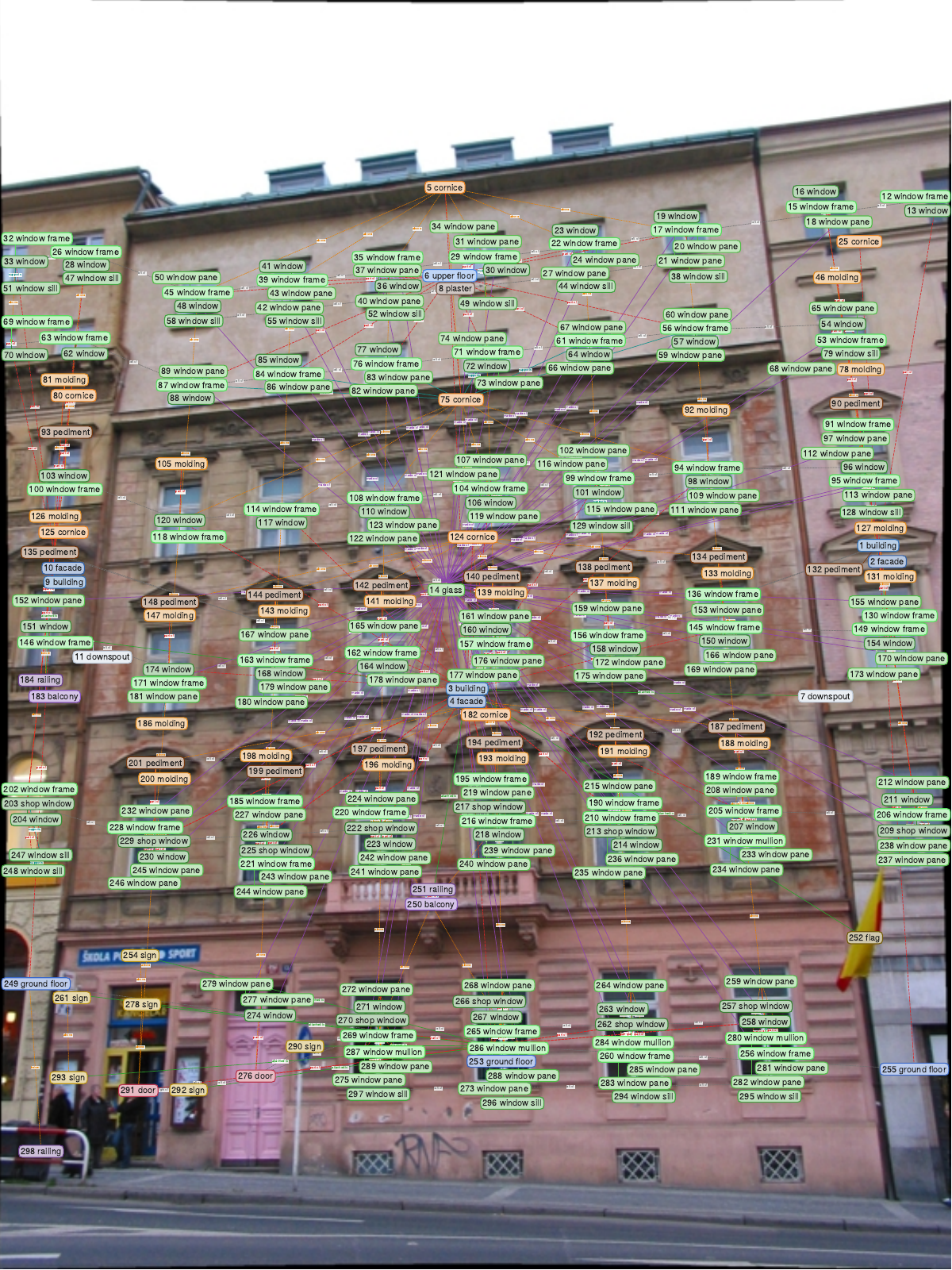}
    \caption{fixed vocabulary}
    \label{fig:supp-facade-d}
  \end{subfigure}
  \caption{The facade under the three prompts, with each scene graph drawn in the image plane. The graphs have 80, 459 and 298 nodes and 262, 794 and 657 relations. Image \texttt{prague\_000002} of the eTRIMS Image Database~\cite{korc-forstner-tr09-etrims}, provided for research purposes.}
  \label{fig:supp-facade}
\end{figure*}

\begin{figure*}[t]
  \centering
  \begin{subfigure}[t]{0.495\textwidth}
    \includegraphics[width=\linewidth]{figures/input_flood.png}
    \caption{input image}
    \label{fig:supp-flood-a}
  \end{subfigure}\hfill
  \begin{subfigure}[t]{0.495\textwidth}
    \includegraphics[width=\linewidth]{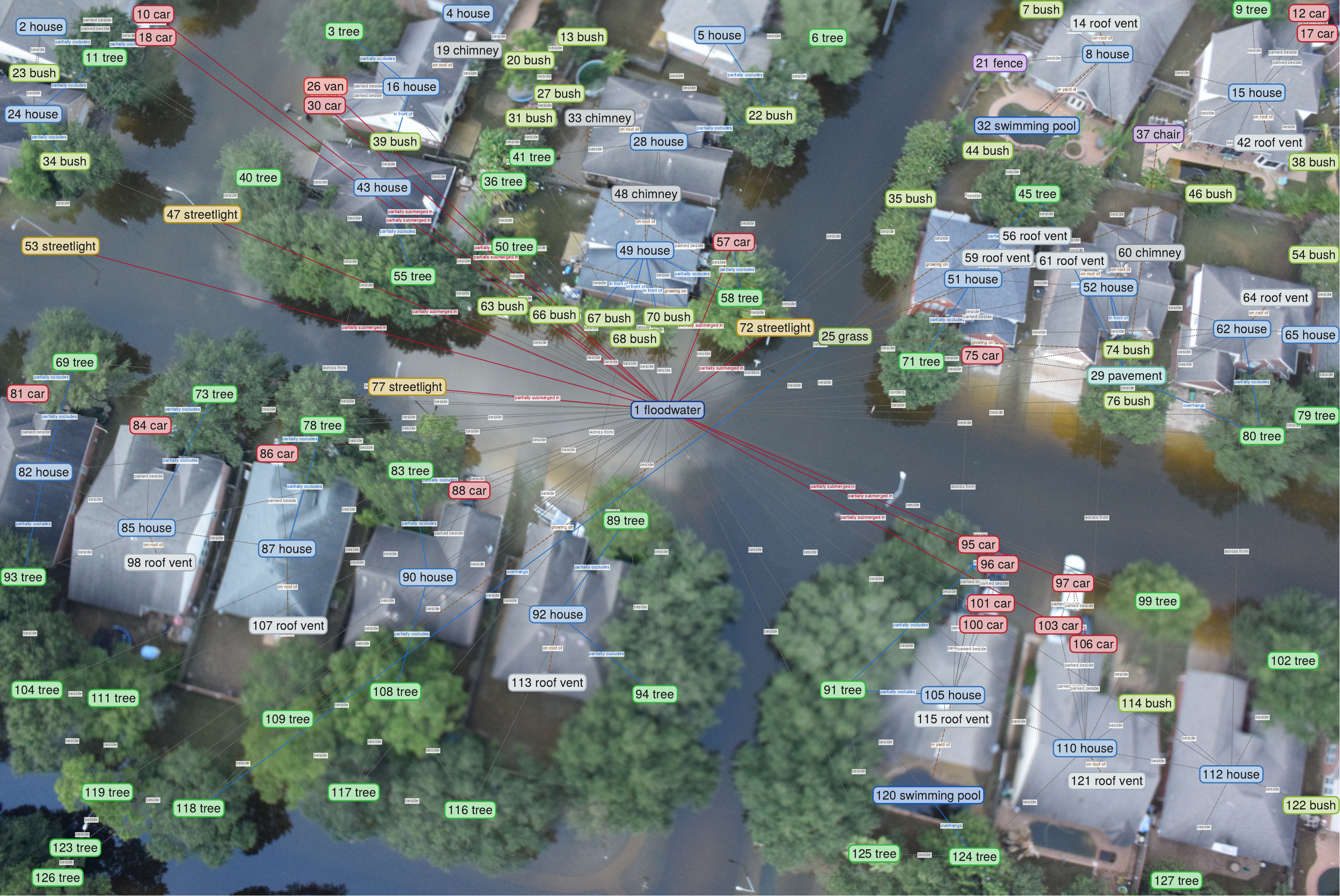}
    \caption{default prompt}
    \label{fig:supp-flood-b}
  \end{subfigure}

  \vspace{2pt}
  \begin{subfigure}[t]{0.495\textwidth}
    \includegraphics[width=\linewidth]{figures/graph_on_flood_domain_prompt.pdf}
    \caption{domain prompt}
    \label{fig:supp-flood-c}
  \end{subfigure}\hfill
  \begin{subfigure}[t]{0.495\textwidth}
    \includegraphics[width=\linewidth]{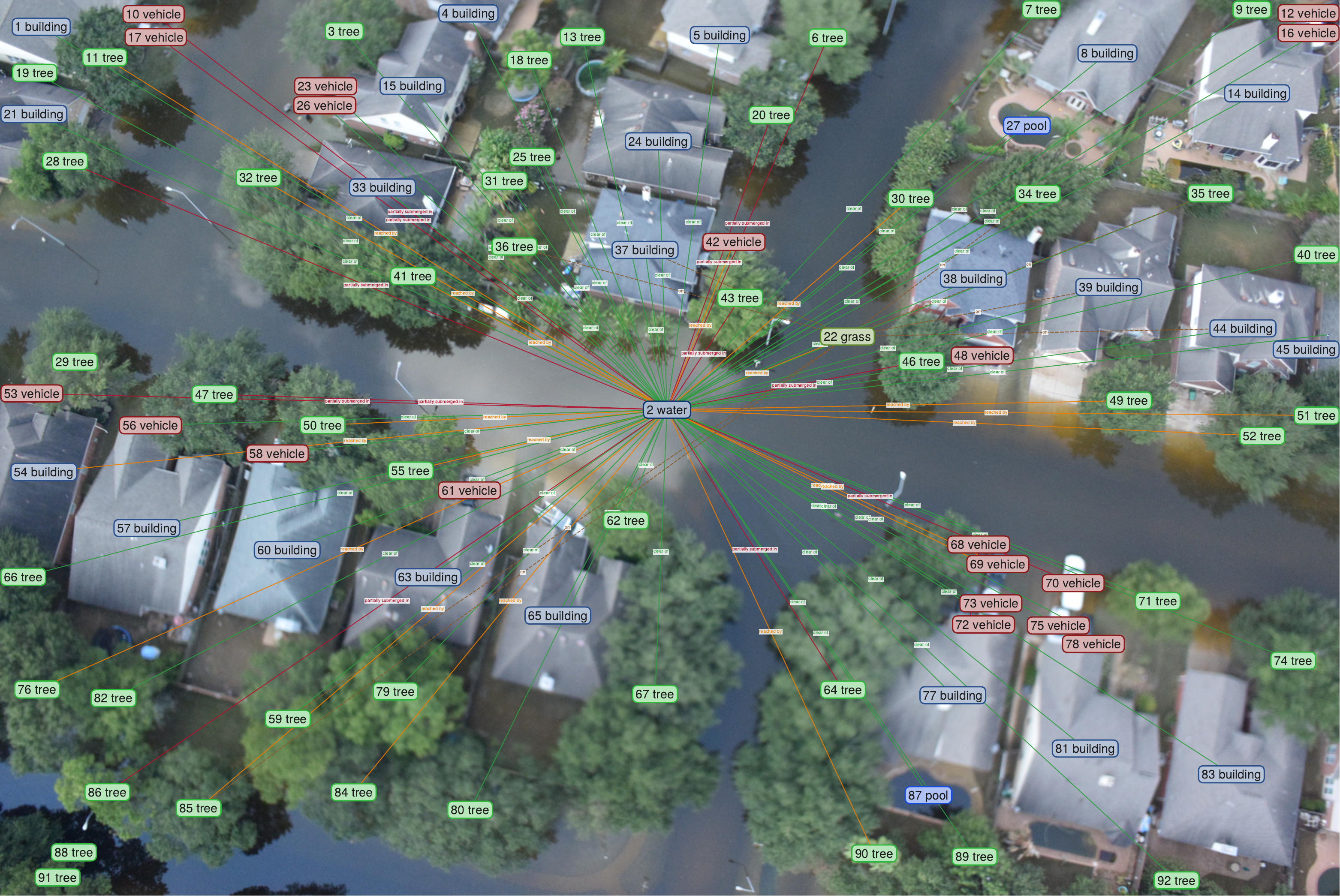}
    \caption{fixed vocabulary}
    \label{fig:supp-flood-d}
  \end{subfigure}
  \caption{The flooded area under the three prompts, with each scene graph drawn in the image plane. The graphs have 127, 112 and 92 nodes and 273, 111 and 96 relations. Image 7599 of FloodNet~\cite{9460988}, CDLA-Permissive 1.0, resized.}
  \label{fig:supp-flood}
\end{figure*}

\paragraph{Facade.}
Under the default prompt the MLLM proposes 20 categories and describes the image as a street scene, with persons, the sidewalk, the road and the sky among its 80 nodes, of which 48 are windows (\cref{fig:supp-facade}). Its 262 relations use 17 predicates, and \pred{part of} appears although the prompt does not ask for it, since every window is stated as part of a building. The domain prompt raises the proposal to 80 categories, which go down to window panes, mullions, lintels and friezes and include materials such as beige stucco. SAM~3 returns regions for 46 of them, and the graph has 459 nodes, among them 91 window panes, 54 window frames and 48 windows, and 794 relations with 13 predicates. Of these, 434 are \pred{part of} relations, which form a hierarchy with links from pane (91), frame (47) and surround (44) to window, from window to facade (47) and from facade to building (3), and every part has exactly one whole, as the prompt asks. The fixed vocabulary yields 298 nodes and 657 relations that use all eight predicates. In both detailed runs the storeys are hardly grounded, because SAM~3 returns regions only for the ground floor and the first floor under the domain prompt and a single region for all upper floors with the fixed vocabulary, so most windows attach to the facade directly. One element can also appear as several nodes, since the MLLM gives several names to the ornaments above the windows and SAM~3 returns the same region for more than one of them. Under the domain prompt, 219 pairs of nodes with different labels cover nearly the same region (IoU of at least 0.85), against 31 pairs with the fixed vocabulary, whose label list holds one label per kind of element.

\paragraph{Flood.}
Under the default prompt the graph has 127 nodes, among them 37 trees, 23 bushes, 22 houses and 18 cars, and the MLLM names the water floodwater by itself (\cref{fig:supp-flood}). Only 77 of its 273 relations involve the water, and in 63 of them an object is merely \pred{beside} it, which does not say how far the water has reached the object. The domain prompt changes this, as its graph has exactly one relation for each of the 111 other nodes and each relates the water to that node. The MLLM made its own scale of seven predicates for them, \pred{does not reach} (35), \pred{approaches} (18), \pred{reaches base} (40), \pred{reaches wheels} (8), \pred{reaches foundation} (5), \pred{floods driveway of} (4) and \pred{partially inundates} (1), so another image can receive other predicates. The fixed vocabulary removes this freedom, since 88 of its 91 other nodes receive exactly one of the listed states, \pred{clear of} (58), \pred{reached by} (18) or \pred{partially submerged in} (12). It also drops what the label list does not contain, here the 23 bushes and 4 streetlights of the two open runs, and SAM~3 finds no region for the road, which lies under water in most of the image.

\section{Benchmark exposure}
\label{sec:supp-exposure}

Training-free means here that no parameter is fitted to scene graph annotations. It does not mean that the frozen models never saw benchmark data. The PSG images come from COCO, which is a common source of pretraining data. For SAM~3, the analysis of \base~\cite{neurosgg2026} found Visual Genome among the documented training data with object annotations and without relation annotations, so node-level results on VG150 are not zero-shot. The pretraining data of the three MLLMs is not documented in enough detail to rule out exposure to benchmark images or annotations. The effect on our conclusions is limited, because PredCls does not involve SAM~3, and the comparison between \base and \ours in \cref{tab:lineage} uses identical backbones, so any exposure is the same on both sides.

\end{document}